\documentclass[10pt]{article} 
\usepackage[letterpaper,margin=0.95in]{geometry}
\usepackage[T1]{fontenc}
\usepackage{times}

\usepackage{amsmath,amsfonts,bm}

\def\eqref#1{equation~\ref{#1}}

\def\1{\bm{1}}

\DeclareMathAlphabet{\mathsfit}{\encodingdefault}{\sfdefault}{m}{sl}
\SetMathAlphabet{\mathsfit}{bold}{\encodingdefault}{\sfdefault}{bx}{n}

\usepackage{url}
\usepackage{amsmath}
\usepackage{amsthm}
\usepackage{amssymb}
\usepackage{amsfonts}
\usepackage{booktabs}
\usepackage{graphicx}
\usepackage{float}
\usepackage{wrapfig}
\usepackage{algorithm}
\usepackage{algpseudocode}
\usepackage[numbers,sort&compress]{natbib}
\usepackage[hidelinks]{hyperref}

\renewcommand{\eqref}[1]{\textup{(\ref{#1})}}
\ifdefined\pdfminorversion
\fi

\newtheorem{theorem}{Theorem}
\newtheorem{corollary}[theorem]{Corollary}

\title{QUASAR: Query-Adaptive Sparse Attention with Recovery for Video Generation}
\hypersetup{pdftitle={QUASAR: Query-Adaptive Sparse Attention with Recovery for Video Generation},pdfauthor={Jingru Li, Gaojun Li, Zhi Chen}}

\author{
Jingru Li \quad Gaojun Li \quad Zhi Chen \\
Moore Threads AI \\
{\small\texttt{jingru.li@mthreads.com \quad gaojun.li@mthreads.com \quad cswccz@gmail.com}}
}
\date{}

\begin{document}

\maketitle

\begin{abstract}
Long spatiotemporal attention in video Diffusion Transformers becomes an inference bottleneck as sequences grow. Existing sparse attention methods can be tightly coupled to sparse-operator implementations, while accuracy compensation may be insufficient or overly complex, limiting the speed-accuracy trade-off of sparse attention. We propose QUASAR, which uses a block-relevance score to select KV blocks for exact computation and restores the contributions of the remaining blocks. Selection has two variants: Full-Domain scores all legal KV blocks, while Candidate-Constrained applies the same score within a candidate set provided by an external sparse-attention method. Recovery estimates the contributions of unselected blocks within the selection domain by default from block summaries of their key/value statistics and combines them with exact attention under the same normalization, with Recovery states at different query granularities. We prove a candidate coverage theorem, an exact selected-set change bound, and a hierarchical recovery bound that separates value dispersion, mass mismatch, and branch normalization. In Wan2.1, QUASAR with per-query Recovery at $85\%$ sparsity achieves VBench AVG5 of $0.8301$ (Dense: $0.8347$) with $1.54\times$ end-to-end speedup. At 720p, QUASAR reaches up to $2.41\times$ end-to-end speedup with more than $93\%$ sparsity while retaining AVG5 $0.8215$, within $0.0053$ of dense attention. Results across sparse-attention backends, video models, KV-block geometries, and hardware demonstrate portability of QUASAR.
\end{abstract}

\section{Introduction}

Diffusion Transformer-based video generation models, e.g. DiT~\cite{Peebles_2023_ICCV}, Wan~\cite{wan2025}, and HunyuanVideo~\cite{kong2024hunyuanvideo}, increasingly operate on longer videos and higher resolutions. Hence, the spatiotemporal sequences grow substantially, making attention blocks the major computation and memory bottleneck for inference. Sparse attention reduces this overhead by computing exact attention only on selected key-value (KV) blocks, as demonstrated by VSA~\cite{zhang2025vsa} and Sparse Video-Gen~\cite{pmlr-v267-xi25c}. It estimates block importance from compressed Query/Key representations or spatiotemporal structure~\cite{zhang2025vsa,shen2025draftattention,pmlr-v267-xi25c}, or reduces scoring cost through methods such as antidiagonal sampling~\cite{pmlr-v267-xu25ag}; exact attention is then computed on the highest-ranked blocks.

However, these methods face two challenges. First, \emph{selection and execution are tightly coupled}: relevance estimation, candidate generation, and block-sparse operators are often designed together. Any change in the candidate generator, backend, or hardware platform may require reimplementation of both selection and execution, while the scoring cost grows with the full KV range, making replacement and reuse difficult. Second, \emph{compensation for unselected blocks can be insufficient or computationally expensive}. Directly discarding such blocks removes their contributions to both the attention numerator and normalization, which can distort the attention output and degrade generation quality. Other mechanisms, such as Taylor expansions, score-based compensation, and error-guided routing~\cite{li2026pisa,zhou2026svgear,li2026solattnacceleratingvideogeneration}, incur additional computational cost; their overhead can dilute speedups at lower sparsity, while their effectiveness degrades as sparsity increases.

To address both challenges, we propose QUASAR (Query-Adaptive Sparse Attention with Recovery). For block selection, QUASAR relies on a mean-pooled block-relevance score and a Top-$K$ rule, applied either to all legal KV blocks (Full-Domain) or within an external candidate set (Candidate-Constrained). The selected blocks are passed to the chosen sparse-attention backend for exact computation. Selection domain and recovery granularity are separate choices: Candidate-Constrained changes only the selection domain, while Recovery granularity controls how many queries share each state. For compensation, Recovery merges block summaries of unselected blocks with the exact attention state under a common normalization. The Recovery state can be shared within query groups of different sizes, from one state per query block to one per query. For candidate methods, the recovery set can be expanded to the full legal KV set while keeping candidate selection unchanged. To allow a flexible trade-off between computational cost and recovery accuracy, we provide output-error bounds for each granularity.

We evaluated QUASAR through extensive experiments on Wan2.1~\cite{wan2025} at 480p and 720p across sparse-attention backends. For 480p videos, QUASAR Full-Domain per-query Recovery achieves up to $1.54\times$ speedup over the FlashAttention-3 (FA3) Dense baseline with VBench AVG5~\cite{Huang_2024_CVPR} of $0.8301$ versus $0.8347$ for Dense. At 720p, QUASAR reaches $2.41\times$ end-to-end speedup over the FA3 Dense baseline while retaining AVG5 $0.8215$, within $0.0053$ of matched Dense, and is faster than every evaluated sparse baseline. Speedups of $1.35\times$--$1.59\times$ are observed on the additional backends, models, and hardware.

The main contributions of this paper are as follows:

\begin{itemize}
    \item \textbf{Unified selection with a coverage guarantee.} The same block score and Top-$K$ rule operate over Full-Domain or an external candidate set. A coverage theorem bounds selection recall from score error and rank margin, so candidate reuse can be assessed before generation.
    \item \textbf{Exact selected-set change bound.} When the two selection domains choose different blocks, the output difference factorizes into displaced attention mass and value geometry, and vanishes when the selected sets coincide.
    \item \textbf{Hierarchical recovery with controllable granularity.} Recovery from block summaries admits one hierarchical output-error bound that separates value dispersion, mass mismatch, and branch normalization, and covers $G_{\mathrm{rec}}=1,2,|G_r|$.
    \item \textbf{Backend-decoupled operator with Full-KV recovery.} The same selection and recovery state runs across exact-attention backends. Full-KV recovery extends candidate methods without changing candidate selection, and the interface transfers across models and hardware. At 720p, it reaches $2.41\times$ end-to-end speedup while retaining AVG5 within $0.0053$ of Dense.
\end{itemize}

\section{Related work}
\paragraph{Query-adaptive sparse selection.}
Video sparse attention estimates which regions merit exact computation. VSA uses pooled representations~\cite{zhang2025vsa}, DraftAttention uses low-resolution Q/K guidance~\cite{shen2025draftattention}, and XAttention samples antidiagonals~\cite{pmlr-v267-xu25ag}. Sparse VideoGen2 uses semantic clustering~\cite{conf/nips/YangXZLZCLLXPCH25}, while SPADE uses 3D blocking and input-adaptive estimation~\cite{2608.03335}. Recent approaches refine selection through hierarchical scoring and token reordering (DFSAttn~\cite{hu2026dfsattn}), denoising-trajectory mask prediction (MOD-DiT~\cite{liu2026moddit}), distilled tile scores (Veda~\cite{han2026veda}), or learned routing (VORTA~\cite{conf/nips/SunTDLJLT25}). QUASAR provides a selection and recovery interface that requires no diffusion-model retraining and reuses candidate indices across exact-attention executors.

\paragraph{Approximating unselected attention.}
PISA approximates the unselected attention tail with block-wise Taylor terms under common normalization~\cite{li2026pisa}; SVG-EAR combines centroid compensation with error-guided routing~\cite{zhou2026svgear}. PASA combines dynamic block allocation, grouped approximation, and stochastic selection~\cite{zhang2026pasa}. QUASAR instead uses block summaries with a controllable query-sharing granularity, while retaining the same selected blocks and state interface.

\begin{figure}[t]
\centering
\includegraphics[width=\textwidth]{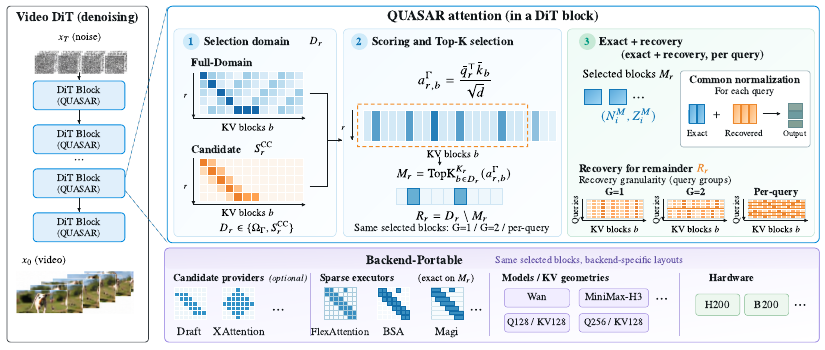}
\caption{\textbf{Overall framework of QUASAR.} The left shows the inputs and Q/K/V projections; the center shows the Full-Domain or Candidate-Constrained selection domain, the blocks selected for exact computation, and the recovery branch; the right shows recovery-state merging for G=1, G=2, and per-query, i.e., $G_{\mathrm{rec}}=1,2,|G_r|$.}
\label{fig:quasar-overview}
\end{figure}

\paragraph{Sparse-attention execution.}
FlashAttention introduced the IO-efficient tiling and online-softmax primitives used by dense and sparse attention~\cite{dao2022flashattention}, with FlashAttention-2 improving parallelism and work partitioning~\cite{dao2023flashattention2} and FlashAttention-3 adding asynchrony and low precision~\cite{shah2024neurips-flashattention3}. Recent video-generation methods combine their selection or approximation policies with specialized block-sparse implementations, including Sparse VideoGen2~\cite{conf/nips/YangXZLZCLLXPCH25}, SPADE~\cite{2608.03335}, and Sol-Attn~\cite{li2026solattnacceleratingvideogeneration}. HVA improves clustering cost and tile utilization~\cite{lee2026hypervattention}. QUASAR targets reuse across backends: the same logical block selection feeds backend-specific execution, while recovery joins the online-softmax state.

\section{Method}
\label{sec:method}
\subsection{Problem formulation and block-selection overview}
\label{subsec:formulation}
\begin{figure}[t]
\centering
\includegraphics[width=\textwidth]{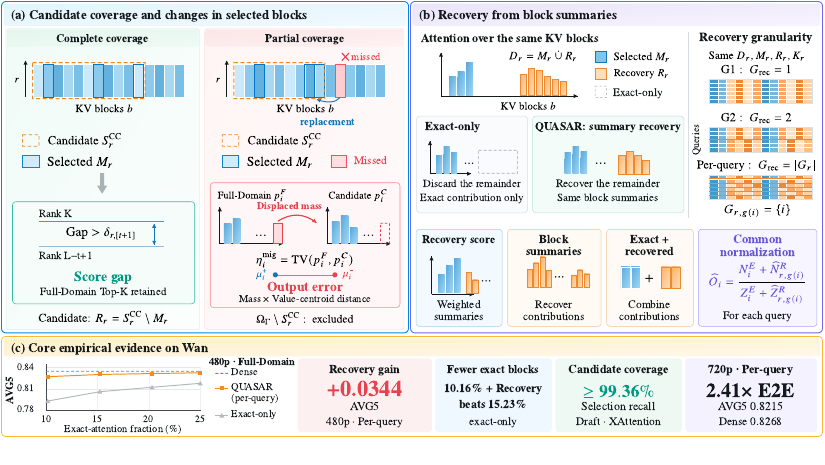}
\caption{\textbf{Candidate coverage, changes in the selected set, and recovery from block summaries.} (a) A Candidate-Constrained set may contain or miss the Full-Domain Top-$K$ blocks. The coverage condition accommodates up to $t\le L-K$ overestimated competitors (Theorem~\ref{thm:candidate-coverage}). (b) Recovery approximates the unselected blocks and merges them with the exact result; the exact branch is labeled E in the figure, and the text writes its state as $(N_i^M,Z_i^M)$ on the exact-computation set $M_r$. (c) Quality and latency under different numbers of exactly computed blocks.}
\label{fig:quasar-principles}
\end{figure}

For each attention head, with its index suppressed, $G_r$ denotes a query block and $B_b$ a KV block under geometry $\Gamma$. Let $\Omega_\Gamma$ contain the mask-valid KV-block indices. QUASAR operates on a selection domain $D_r$: Full-Domain uses $D_r=\Omega_\Gamma$, and Candidate-Constrained uses an externally supplied $D_r=S_r^{\mathrm{CC}}\subseteq\Omega_\Gamma$. It partitions this domain into the exact-computation set $M_r$ and recovery set $R_r$; together they define the Recovery branch (Figure~\ref{fig:quasar-overview}). DraftAttention and XAttention serve as external candidate generators; we denote the corresponding modes Draft Candidate and XAttention Candidate. Figure~\ref{fig:quasar-principles} summarizes the theory: panel (a) shows the complete and partial coverage cases of Theorem~\ref{thm:candidate-coverage} and Corollary~\ref{cor:one-sided-coverage}, panel (b) shows the exact/recovery partition analyzed in Theorem~\ref{thm:candidate-migration-error} and Theorem~\ref{thm:hierarchical-vblock}, and panel (c) shows the resulting quality--latency trade-off.

Both configurations use mean-pooled queries $\bar q_r=|G_r|^{-1}\sum_{i\in G_r}q_i$ and keys $\bar k_b=|B_b|^{-1}\sum_{j\in B_b}k_j$ to score each KV block $B_b$:
\begin{equation}
a_{r,b}^{\Gamma}=\frac{\bar q_r^{\top}\bar k_b}{\sqrt d},\quad b\in D_r.
\label{eq:block-relevance}
\end{equation}
For an exact-block count $K$ (the number of blocks computed exactly), set $K_r=\min(K,|D_r|)$. Both selection modes choose the highest-scoring $K_r$ blocks:
\begin{equation}
M_r=\operatorname{TopK}_{b\in D_r}^{K_r}(a_{r,b}^{\Gamma}),
\qquad R_r=D_r\setminus M_r.
\label{eq:selection-and-remainder}
\end{equation}
Candidate generators may always include structural blocks, such as Draft's first-frame and same-frame blocks, in $D_r$; the final Top-$K$ still determines $M_r$. Candidate-Constrained uses $D_r=S_r^{\mathrm{CC}}$ by default. Full-KV recovery keeps $M_r$ from the candidate selection and sets $D_r=\Omega_\Gamma$ for recovery, so $R_r=\Omega_\Gamma\setminus M_r$ and the recovery equations below apply unchanged. Set-equality guarantees use a common tie rule; our numerical reference orders equal scores by ascending logical block ID.

\begin{theorem}[Candidate coverage]
\label{thm:candidate-coverage}
Let $\widehat a_{r,b}$ denote the estimated block score used for candidate selection, $F_r=M_r^{\mathrm{FD}}$, $e_{r,b}=\widehat a_{r,b}-a_{r,b}^\Gamma$, and $\delta_{r,c}=e_{r,c}-\min_{b\in F_r}e_{r,b}$ for $c\notin F_r$, ordered as $\delta_{r,[1]}\geq\delta_{r,[2]}\geq\cdots$. For $1\leq K\leq L<|\Omega_\Gamma|$, suppose $S_r^{\mathrm{CC}}$ contains the Top-$L$ blocks under the estimated score $\widehat a_r$. If, for some $t\in\{0,\ldots,L-K\}$,
\begin{equation}
a_{r,(K)}^\Gamma-a_{r,(L-t+1)}^\Gamma>\delta_{r,[t+1]},
\label{eq:candidate-coverage-margin}
\end{equation}
then $F_r\subseteq S_r^{\mathrm{CC}}$ and $M_r^{\mathrm{CC}}=M_r^{\mathrm{FD}}$ under the common final score and the deterministic tie rule.
\end{theorem}

\begin{corollary}[One-sided coverage condition]
\label{cor:one-sided-coverage}
Let $T_r^L=\operatorname{TopK}_{b\in\Omega_\Gamma}^{L}(a_{r,b}^\Gamma)$,
$\epsilon_r^-=\max_{b\in F_r}(a_{r,b}^\Gamma-\widehat a_{r,b})_+$, and
$\epsilon_r^+=\max_{c\notin T_r^L}(\widehat a_{r,c}-a_{r,c}^\Gamma)_+$.
If
\begin{equation}
a_{r,(K)}^\Gamma-a_{r,(L+1)}^\Gamma>\epsilon_r^-+\epsilon_r^+,
\label{eq:one-sided-coverage}
\end{equation}
then $F_r\subseteq S_r^{\mathrm{CC}}$.
\end{corollary}

The $L-K$ extra slots accommodate $t$ overestimated competitors; coverage depends on the $(t+1)$st largest relative error. Under $|e_{r,b}|\leq\epsilon_r$, we have $\delta_{r,[1]}\leq2\epsilon_r$, so $t=0$ recovers the sufficient condition $a_{r,(K)}^\Gamma-a_{r,(L+1)}^\Gamma>2\epsilon_r$. Corollary~\ref{cor:one-sided-coverage} replaces $2\epsilon_r$ by the sum of one-sided underestimation and overestimation errors and is never looser. Coverage can therefore be checked offline from score-error statistics and rank margins without a full generation run. Appendix~\ref{app:structural-coverage} gives the proof and extensions. If coverage fails, let $F$ and $C$ denote the Full-Domain and Candidate-Constrained exact-computation sets, with normalized exact outputs $O_i^{\mathrm{FD}}$ and $O_i^{\mathrm{CC}}$. Their output difference satisfies
\begin{equation}
\begin{aligned}
\eta_i^{\mathrm{mig}}=
\max\left\{
\frac{W_i(F\setminus C)}{W_i(F)},
\frac{W_i(C\setminus F)}{W_i(C)}
\right\},\qquad
\left\|O_i^{\mathrm{FD}}-O_i^{\mathrm{CC}}\right\|_2
\leq \eta_i^{\mathrm{mig}}\left\|\mu_i^+-\mu_i^-\right\|_2.
\end{aligned}
\label{eq:main-migration-factorization}
\end{equation}
Here $W_i(A)$ is the exact attention mass of the block set $A$; the value centroids $\mu_i^\pm$ and the proof are given in Appendix~\ref{app:candidate-migration-error}. The bound is zero when $F=C$ and grows linearly with the displaced mass $\eta_i^{\mathrm{mig}}$ and the value-centroid spread $\|\mu_i^+-\mu_i^-\|_2$.

\begin{algorithm}[t]
\caption{QUASAR block selection and recovery}
\label{alg:quasar}
\begin{algorithmic}[1]
\Require $Q,K,V$, $\Gamma$, $\{D_r\}$, $\{K_r\}$, $G_{\mathrm{rec}}$, $\beta$
\Ensure $\{\widehat O_i\}_i$, $\{E_{\beta,r}\}_r$
\For{each query block $G_r$}
    \State $M_r\gets\operatorname{TopK}_{b\in D_r}^{K_r}(a_{r,b}^{\Gamma})$
    \State $R_r\gets D_r\setminus M_r$
    \State $E_{\beta,r}\gets\Lambda_\beta(M_r;\Gamma_\beta)$
    \State partition $G_r$ into $G_{\mathrm{rec}}$ groups
    \For{each group $G_{r,g}$}
        \State $(\widehat Z^R_{r,g},\widehat N^R_{r,g})\gets\operatorname{RecoveryState}(R_r,\rho_{r,g}^{\Gamma},V)$
    \EndFor
    \For{each query $i\in G_r$}
        \State $(N_i^M,Z_i^M)\gets\operatorname{ExactState}(i,E_{\beta,r},Q,K,V)$
        \State $\widehat O_i\gets(N_i^M+\widehat N^R_{r,g(i)})/(Z_i^M+\widehat Z^R_{r,g(i)})$
    \EndFor
\EndFor
\State \Return $\{\widehat O_i\}_i,\{E_{\beta,r}\}_r$
\end{algorithmic}
\end{algorithm}

\subsection{Composable execution and recovery granularity}
\label{subsec:execution-recovery}

\paragraph{Backend mapping.}
Backend $\beta$ maps the logical exact-computation set to its execution representation, $E_{\beta,r}=\Lambda_\beta(M_r;\Gamma_\beta)$, and returns the exact numerator--denominator state $(N_i^M,Z_i^M)$ for each query. The common scorer and selector consume candidate block indices; the executor (the backend-specific exact-attention implementation) consumes $M_r$; recovery consumes $R_r$. This separation allows the same selection to run on different backends (Figure~\ref{fig:quasar-overview}, center). Appendix~\ref{app:operator-integration} specifies the interface and measured costs.

\paragraph{Recovery granularity.}
Here $G_{\mathrm{rec}}$ denotes the number of query groups used by Recovery. The recovery partitions the query block but keeps the same recovery set $R_r$ for all groups:
\begin{equation}
G_r=\mathbin{\dot\bigcup}_{g=1}^{G_{\mathrm{rec}}}G_{r,g},
\qquad
\bar q_{r,g}=\frac{1}{|G_{r,g}|}\sum_{i\in G_{r,g}}q_i,
\qquad
\rho_{r,g,b}^{\Gamma}=\frac{\bar q_{r,g}^{\top}\bar k_b}{\sqrt d},\quad b\in R_r.
\label{eq:group-recovery-partition}
\end{equation}
Let $\mathcal V_r$ be the valid KV-token set shared by $G_r$, and define $n_b=|B_b\cap\mathcal V_r|$, $V_b^\Sigma=\sum_{j\in B_b\cap\mathcal V_r}v_j$, and $R_r^+=\{b\in R_r:n_b>0\}$. For block $b$, we refer to $(\bar k_b,V_b^\Sigma,n_b)$ as its block summary: mean key, summed value over valid tokens, and valid-token count. The recovery state at group $g$ is
\begin{equation}
\widehat Z^R_{r,g}=\sum_{b\in R_r^+}n_b e^{\rho_{r,g,b}^{\Gamma}},
\qquad
\widehat N^R_{r,g}=\sum_{b\in R_r^+}e^{\rho_{r,g,b}^{\Gamma}}V_b^\Sigma.
\label{eq:group-recovery-state}
\end{equation}
The same pair $(\widehat N^R_{r,g},\widehat Z^R_{r,g})$ is reused for every query $i\in G_{r,g}$. The exact and recovery states use common normalization:
\begin{equation}
\widehat O_i=
\frac{N_i^M+\widehat N^R_{r,g(i)}}
     {Z_i^M+\widehat Z^R_{r,g(i)}}.
\label{eq:group-recovery-merge}
\end{equation}

\paragraph{Per-query recovery.}
With $G_{\mathrm{rec}}=1$ or $2$, the query block is split into one or two groups, and all queries in a group share one recovery state. With $G_{\mathrm{rec}}=|G_r|$, each query has its own weights over the same summaries. For nested partitions, the query-sharing term in the squared block-logit error is nonnegative and vanishes for per-query recovery (Appendix~\ref{app:recovery-operator-design}). KV-block refinement can reduce the remaining within-block variation. Algorithm~\ref{alg:quasar} summarizes the common computation.

\subsection{Attention-output error bounds}
\label{subsec:error-analysis}

For a query $i\in G_{r,g(i)}$, the exact output over the selection domain $D_r=M_r\mathbin{\dot\cup}R_r$ is the mixture
\begin{equation}
O_i=(1-\alpha_i)O_i^M+\alpha_i O_i^R,
\qquad
\alpha_i=\frac{Z_i^R}{Z_i^M+Z_i^R},
\label{eq:main-exact-branch-mixture}
\end{equation}
while Eq.~\eqref{eq:group-recovery-merge} uses the recovered branch weight

\begin{equation}
\widehat\alpha_{i,g}=
\frac{\widehat Z^R_{r,g}}{Z_i^M+\widehat Z^R_{r,g}}.
\label{eq:main-recovered-branch-weight}
\end{equation}
The total variation (TV) terms~\cite{gibbs2002probabilitymetrics} measure within-block deviation from uniform token weights and mismatch between exact and recovered block masses; the value diameters scale their output impact. Appendix~\ref{app:recovery-analysis-definitions} defines these quantities.

\begin{theorem}[Hierarchical output error for recovery from block summaries]
\label{thm:hierarchical-vblock}
For every query with positive exact and recovered normalization, the output error decomposes as
\begin{equation}
\widehat O_i-O_i
=\Delta_i^{\mathrm{within}}
 +\Delta_i^{\mathrm{between}}
 +\Delta_i^{\mathrm{branch}},
\label{eq:hierarchical-vblock-exact-decomposition}
\end{equation}
and obeys the single hierarchical bound
\begin{equation}
\begin{aligned}
\|\widehat O_i-O_i\|_2
&\leq B_i^{\mathrm{within}}+B_i^{\mathrm{between}}+B_i^{\mathrm{branch}} \\
&=\widehat\alpha_{i,g(i)}\!
\left[\sum_{b\in R_r^+}\beta_{i,b}\tau_{i,b}^{\mathrm{tok}}D_b^V
+\tau_{i,g(i)}^{\mathrm{blk}}D_R^{\bar V}\right]
+|\widehat\alpha_{i,g(i)}-\alpha_i|\Delta_i^{RM}.
\end{aligned}
\label{eq:hierarchical-vblock-bound}
\end{equation}
The right-hand side defines $B_i^{\mathrm{hier}}$; its three terms correspond to within-block value approximation, between-block mass mismatch, and mismatch between exact and recovery branch weights.
\end{theorem}

\begin{proof}[Proof sketch]
Expanding the mixture in Eq.~\eqref{eq:main-exact-branch-mixture} around $\bar v_b$ gives $\widehat O_i-O_i=\Delta_i^{\mathrm{within}}+\Delta_i^{\mathrm{between}}+\Delta_i^{\mathrm{branch}}$. TV and value diameters bound the first two terms; the third satisfies $\|\Delta_i^{\mathrm{branch}}\|_2\leq|\widehat\alpha_{i,g(i)}-\alpha_i|\Delta_i^{RM}$. The triangle inequality yields Eq.~\eqref{eq:hierarchical-vblock-bound}. See Appendix~\ref{app:hierarchical-vblock-proof} for the full proof.
\end{proof}

Because the three terms isolate value dispersion, mass mismatch, and branch normalization, the bound can compare recovery granularities offline on fixed Q/K/V without retraining the model. Appendix~\ref{app:direct-logit-bound} turns query deviations and key/value radii into an input-dependent error bound without enumerating token-pair logits; per-query recovery removes its query-sharing term. The per-query error reduction in Table~\ref{tab:granularity-recorded-tensors} and the KV-refinement results in Table~\ref{tab:kv-summary-refinement} are consistent with this analysis.

\section{Experiments}

\subsection{Experimental setup}
\label{sec:experimental-setup}

\paragraph{Models and runtime environment.}
We conduct the main experiments on Wan2.1~\cite{wan2025} using the LightX2V~\cite{lightx2v} inference framework on NVIDIA H200 GPUs, generating 81-frame videos at $480\times832$ (480p) and $720\times1280$ (720p) with 50 denoising steps. Paired comparisons share the checkpoint, generation configuration, prompts, and seed. Sparsity is the fraction of legal KV blocks that are not computed exactly. Sparse execution uses FlexAttention~\cite{conf/mlsys/DongFGLH25}, Block Sparse Attention (BSA)~\cite{guo2024blocksparse}, or Magi~\cite{magiattention2025} with Q128/KV128 blocks.

\paragraph{Attention and candidate configurations.}
We compare FA3 Dense, existing sparse methods, and QUASAR with Full-Domain, Draft, or XAttention selection. The 480p main QUASAR configurations span 75.00\%--84.77\% sparsity; controlled comparisons vary candidate coverage and recovery granularity. Candidate fraction is the number of candidate KV blocks divided by the number of legal KV blocks, averaged over query blocks. The 720p sweep includes dense-prefix schedules of zero, two, and five steps, where a $k$-step prefix applies dense attention to the first $k$ denoising steps. The H200 generation comparison uses FA3 for Dense and Magi for QUASAR; same-backend operator controls isolate the effect of sparse execution (Appendix Table~\ref{tab:appendix-operator-backends}).

\paragraph{Quality and latency evaluation.}
We evaluate complete videos with VBench~\cite{huang2025vbench++}. AVG5 averages Subject Consistency (Sub.), Background Consistency (BG), Motion Smoothness (Mot.), Aesthetic Quality (Aes.), and normalized Imaging Quality (Img.). Dynamic Degree (Dyn) is reported separately: a higher value means a larger fraction of videos have appreciable motion, and is interpreted alongside smoothness and consistency. E2E uses the full pipeline interval. Appendix~\ref{app:experimental-protocol} specifies the prompts, seeds, aggregation, and timing boundaries.
Rel-L2 denotes the relative L2 error of the attention output with respect to the matched Dense output computed on the same recorded inputs.

\subsection{Main results, coverage, and recovery}
\label{sec:main-results}
\paragraph{Quality, sparsity, and latency.}
At 480p, QUASAR Full-Domain reaches $0.8301$--$0.8325$ AVG5 versus Dense $0.8347$, reducing E2E latency from $272.657$ s to $177.155$--$191.568$ s (up to $1.54\times$; Table~\ref{tab:wan-main}). At 720p, its fastest no-prefix run achieves $2.41\times$ E2E speedup with $0.8215$ AVG5. With a two-step dense prefix, K52 reaches $0.8223$ AVG5 at $2.19\times$ versus K39 with five steps ($0.8203$, $2.11\times$), and K64 reaches $0.8241$ at $2.11\times$ versus K52 with five steps ($0.8230$, $2.04\times$). These configurations outperform every evaluated sparse baseline in latency and remain within $0.007$ AVG5 of matched Dense. Same-backend FlexAttention execution at 79.69\% sparsity reduces the fixed-set attention call from $57.738$ to $12.651$ ms ($4.564\times$); Magi reaches $11.949$ ms ($2.537\times$ relative to matched FA3 Dense; Appendix Table~\ref{tab:appendix-operator-backends}).

\begin{table}[t]
\centering
\caption{\textbf{Quality, sparsity, and latency on Wan.} Both Full-Domain and Candidate-Constrained use per-query recovery. For 720p, prefix 0 and 5 rows are shown. Sparsity is computed from each method's exact blocks, and E2E includes any dense prefix. Bold marks the best AVG5, E2E, and speedup within each block.}
\label{tab:wan-main}
\scriptsize
\setlength{\tabcolsep}{4.8pt}
\begin{tabular}{@{}lrrrrrrrrrr@{}}
\toprule
\textbf{Method} & \textbf{Sparsity} & \textbf{AVG5} & \textbf{Sub.} & \textbf{BG} & \textbf{Mot.} & \textbf{Aes.} & \textbf{Img.} & \textbf{Dyn.} & \textbf{E2E(s)} & \textbf{Speedup} \\
\midrule
\multicolumn{11}{@{}l}{\textit{480p ($480\times832$)}} \\
Dense & 0.00\% & 0.8347 & 0.9753 & 0.9703 & 0.9921 & 0.5627 & 0.6732 & 0.3438 & 272.657 & 1.00$\times$ \\
DraftAttention & 75.00\% & 0.8207 & 0.9577 & 0.9627 & 0.9899 & 0.5496 & 0.6437 & 0.4271 & 241.722 & 1.13$\times$ \\
Sol-Attn ($\tau=2$) & 88.52\% & 0.8343 & 0.9720 & 0.9681 & 0.9922 & 0.5615 & 0.6778 & 0.3542 & 200.498 & 1.36$\times$ \\
XAttention & 75.00\% & 0.8169 & 0.9497 & 0.9591 & 0.9901 & 0.5479 & 0.6373 & 0.4167 & 204.345 & 1.33$\times$ \\
PISA & 85.16\% & 0.8348 & 0.9725 & 0.9684 & 0.9924 & 0.5640 & 0.6768 & 0.3438 & 200.076 & 1.36$\times$ \\
SVG2 & 89.36\% & 0.8332 & 0.9741 & 0.9688 & 0.9920 & 0.5621 & 0.6690 & 0.3333 & 283.679 & 0.96$\times$ \\
\midrule
\multicolumn{11}{@{}l}{\textit{QUASAR Full-Domain with per-query recovery}} \\
Full-Domain & 79.69\% & 0.8314 & 0.9651 & 0.9665 & 0.9916 & 0.5526 & 0.6813 & 0.4167 & 184.304 & 1.48$\times$ \\
Full-Domain & 84.77\% & 0.8301 & 0.9613 & 0.9626 & 0.9915 & 0.5492 & 0.6858 & 0.3958 & \textbf{177.155} & \textbf{1.54$\times$} \\
Full-Domain & 75.00\% & \textbf{0.8325} & 0.9675 & 0.9670 & 0.9916 & 0.5551 & 0.6812 & 0.4167 & 191.568 & 1.42$\times$ \\
\multicolumn{11}{@{}l}{\textit{QUASAR Candidate-Constrained}} \\
Draft Candidate & 79.69\% & 0.8249 & 0.9539 & 0.9604 & 0.9904 & 0.5492 & 0.6704 & 0.4583 & 187.234 & 1.46$\times$ \\
XAttention Candidate & 79.69\% & 0.8264 & 0.9605 & 0.9610 & 0.9911 & 0.5498 & 0.6694 & 0.4375 & 195.215 & 1.40$\times$ \\
\midrule
\multicolumn{11}{@{}l}{\textit{720p ($720\times1280$)}} \\
Dense & 0.00\% & 0.8268 & 0.9517 & 0.9592 & 0.9875 & 0.5620 & 0.6738 & 0.5104 & 1031.087 & 1.00$\times$ \\
DraftAttention & 75.00\% & 0.8009 & 0.8985 & 0.9366 & 0.9806 & 0.5423 & 0.6462 & 0.6875 & 664.637 & 1.55$\times$ \\
XAttention & 80.03\% & 0.7957 & 0.8940 & 0.9358 & 0.9806 & 0.5339 & 0.6342 & 0.6563 & 562.209 & 1.83$\times$ \\
Sol-Attn ($\tau=2$) & 88.52\% & 0.8272 & 0.9486 & 0.9614 & 0.9884 & 0.5585 & 0.6789 & 0.5313 & 584.440 & 1.76$\times$ \\
PISA & 85.16\% & 0.8279 & 0.9488 & 0.9594 & 0.9880 & 0.5639 & 0.6791 & 0.5104 & 647.646 & 1.59$\times$ \\
SVG2 & 89.36\% & 0.8243 & 0.9479 & 0.9584 & 0.9870 & 0.5586 & 0.6696 & 0.4688 & 882.280 & 1.17$\times$ \\
\midrule
\multicolumn{11}{@{}l}{\textit{QUASAR Full-Domain with per-query recovery}} \\
Full-Domain (prefix 0) & 93.40\% & 0.8215 & 0.9360 & 0.9573 & 0.9875 & 0.5441 & 0.6825 & 0.5729 & \textbf{428.712} & \textbf{2.41$\times$} \\
Full-Domain (prefix 5) & 91.20\% & {0.8230} & {0.9449} & 0.9566 & {0.9884} & 0.5533 & 0.6718 & 0.5313 & 506.179 & 2.04$\times$ \\
Full-Domain (prefix 0) & 89.17\% & \textbf{0.8247} & 0.9340 & 0.9538 & 0.9862 & 0.5522 & 0.6972 & 0.5938 & 465.129 & 2.22$\times$ \\
XAttention (prefix 5) & 91.20\% & 0.8227 & 0.9428 & 0.9567 & 0.9882 & 0.5561 & 0.6696 & 0.5521 & 519.946 & 1.98$\times$ \\
\bottomrule
\end{tabular}
\end{table}

\begin{figure}[t]
\centering
\includegraphics[width=\textwidth]{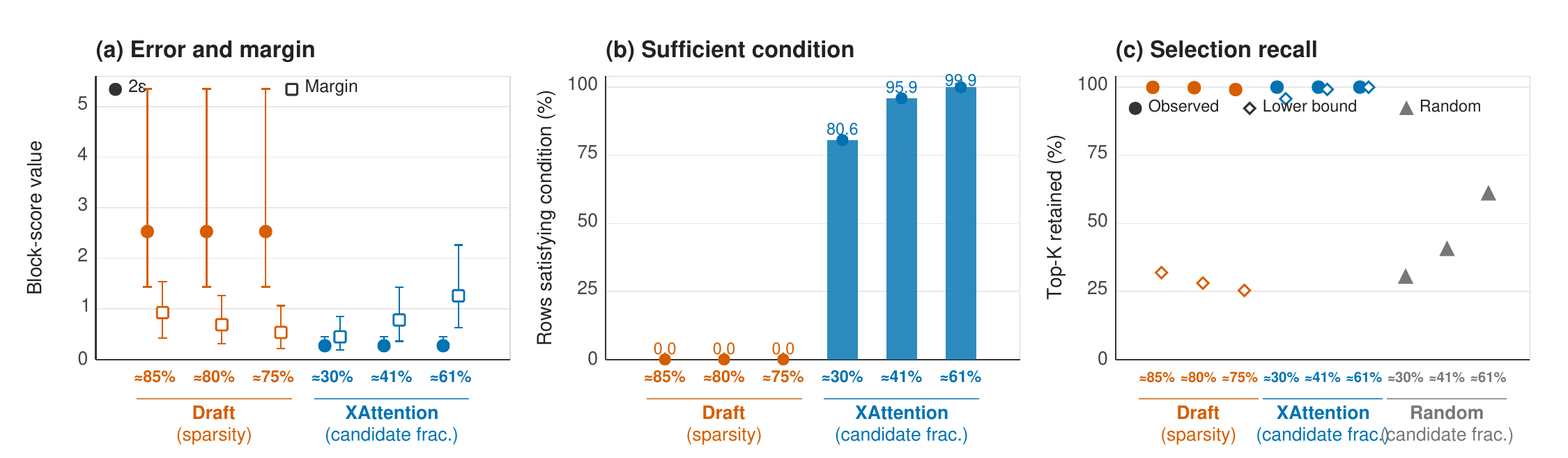}
\caption{\textbf{Candidate-set coverage analysis.}
(a) Twice the score error and the Full-Domain rank gap (median and 5th--95th percentiles).
(b) Fraction satisfying the uniform-error $2\epsilon_r$ condition.
(c) Observed selection recall and its per-block lower bound, with matched Random controls. }
\label{fig:candidate-coverage-diagnostics}
\end{figure}

\paragraph{Candidate coverage.}
XAttention Candidate scores 354 of 591 legal KV blocks at 720p and 156 of 256 at 480p. Table~\ref{tab:candidate-coverage} relates this reduction to selection recall and generation quality: Draft retains at least $99.363\%$ of Full-Domain selections; XAttention retains at least $99.992\%$ at candidate fractions of 30.47\%, 40.63\%, and 60.94\%, while matched random candidates retain 30.389\%--60.956\%. At 79.69\% sparsity, AVG5 is $0.8314$ for Full-Domain, $0.8264$ for XAttention Candidate, and $0.8249$ for Draft Candidate, within $0.0065$ AVG5 of Full-Domain. On MiniMax-H3, both candidate methods report AVG5 $0.8306$ (Table~\ref{tab:h3-transfer}). Both candidate methods match Full-Domain within $0.0065$ AVG5, while candidate generation adds 0.675--3.800~ms per attention call (Table~\ref{tab:recording-operator-components}). Figure~\ref{fig:candidate-coverage-diagnostics} relates observed recall to the uniform-error specialization of Theorem~\ref{thm:candidate-coverage}.

\begin{table}[t]
\centering
\caption{\textbf{Candidate coverage and matched random controls.} Draft varies the sparsity at a fixed mean candidate fraction. XAttention and Random vary the candidate fraction at the same 79.69\% sparsity. Selection recall is evaluated on recorded Q/K/V tensors.}
\label{tab:candidate-coverage}
\scriptsize
\setlength{\tabcolsep}{7pt}
\begin{tabular}{@{}lrrrrr@{}}
\toprule
\textbf{Candidate generator} & \textbf{Candidate frac. } & \textbf{Sparsity$\uparrow$} & \textbf{Selection recall$\uparrow$} & \textbf{AVG5$\uparrow$} & \textbf{E2E (s)$\downarrow$} \\
\midrule
Draft & 53.38\% & 84.77\% & 99.964\% & 0.8208 & \textbf{179.731} \\
Draft & 53.38\% & 79.69\% & 99.820\% & 0.8249 & 187.234 \\
Draft & 53.38\% & 75.00\% & 99.363\% & 0.8259 & 193.862 \\
\midrule
XAttention & 30.47\% & 79.69\% & 99.992\% & 0.8173 & 200.631 \\
XAttention & 40.63\% & 79.69\% & 100.000\% & 0.8204 & 200.749 \\
XAttention & 60.94\% & 79.69\% & 100.000\% & \textbf{0.8264} & 195.215 \\
\midrule
Random & 30.47\% & 79.69\% & 30.389\% & 0.7312 & 183.836 \\
Random & 40.63\% & 79.69\% & 40.554\% & 0.7799 & 184.016 \\
Random & 60.94\% & 79.69\% & 60.956\% & 0.8091 & 184.312 \\
\bottomrule
\end{tabular}
\end{table}

With XAttention candidates, QUASAR improves both quality and E2E speedup over standalone XAttention at their reported sparsities: at 480p, AVG5 and speedup increase from $0.8169$ and $1.33\times$ to $0.8264$ and $1.40\times$ (Table~\ref{tab:wan-main}); at 720p, they rise from $0.7957$ and $1.83\times$ to $0.8140$ and $2.15\times$ (Appendix Table~\ref{tab:appendix-wan-720p-sweep}). At matched 75.00\% sparsity on 480p, the XAttention Candidate method still raises AVG5 to $0.8273$ while reducing E2E from $204.345$ to $202.928$~s (Appendix Table~\ref{tab:xattention-per-query-exact-sweep}). With five initial dense steps at 720p, it reaches a higher-quality point of $0.8227$ AVG5 at $1.98\times$ speedup.

\paragraph{Full-KV recovery for candidate methods.}
For candidate methods, recovering only $C\setminus M$ leaves $\Omega\setminus C$ uncompensated. We therefore evaluate Full-KV recovery for the same candidate methods: Recovery over $\Omega\setminus M=(C\setminus M)\cup(\Omega\setminus C)$, while keeping candidate construction and exact-block selection unchanged. With matched partitioning, summaries, granularity, and normalization, the exact and recovery sets coincide with those of Full-Domain, so Full-KV recovery and Full-Domain produce the same output. Table~\ref{tab:fullkv-candidate} reports operator cost and E2E. Recovering $\Omega\setminus M$ lowers the recorded Wan Rel-L2 of Draft from 0.189781 to 0.185251 and of XAttention from 0.189740 to 0.185247, matching Full-Domain (0.185249), with call-time changes below 0.1~ms. At 96 prompts, Full-KV recovery reaches AVG5 0.830481 for Draft and 0.831439 for XAttention, versus Full-Domain 0.831410, at 184.057~s and 196.400~s, respectively. Candidate methods can thus retain their selection design and obtain the Full-KV recovery benefit.

\begin{table}[t]
\centering
\caption{\textbf{Full-KV recovery for candidate methods (Wan 480p).} Top rows report attention-call time (ms) / Rel-L2; bottom rows report AVG5 and E2E.}
\label{tab:fullkv-candidate}
\scriptsize
\setlength{\tabcolsep}{4pt}
\begin{tabular}{@{}lrr@{}}
\toprule
\textbf{Selection} & \textbf{$C\setminus M$} & \textbf{$\Omega\setminus M$} \\
\midrule
Full-Domain & 11.0603 / 0.185249 & 11.0020 / 0.185249 \\
Draft & 11.4586 / 0.189781 & 11.5461 / 0.185251 \\
XAttention & 11.6635 / 0.189740 & 11.5701 / 0.185247 \\
\midrule
\textbf{Configuration} & \textbf{AVG5$\uparrow$} & \textbf{E2E (s)$\downarrow$} \\
\midrule
Full-Domain K52 & 0.831410 & 184.304 \\
Draft, $\Omega\setminus M$ & 0.830481 & \textbf{184.057} \\
XAttention, $\Omega\setminus M$ & \textbf{0.831439} & 196.400 \\
\bottomrule
\end{tabular}
\end{table}

Beyond AVG5, Appendix Table~\ref{tab:semantic-metrics} reports Overall Consistency and Temporal Flickering for the same prompts. QUASAR Full-Domain reaches 0.244452 (K39) and 0.243541 (K52) on Overall Consistency at 480p, and 0.242116 (K39) and 0.242479 (K52) at 720p; Dense reaches 0.239064 and 0.231859. On Temporal Flickering, QUASAR Full-Domain reaches 0.985091 and 0.985037 at 480p (Dense 0.986623), and 0.978825 and 0.977326 at 720p (Dense 0.976967).

\label{sec:recovery-results}
\subsection{Recovery and quality--latency trade-offs}

\begin{figure}[t]
\centering
\includegraphics[width=\textwidth]{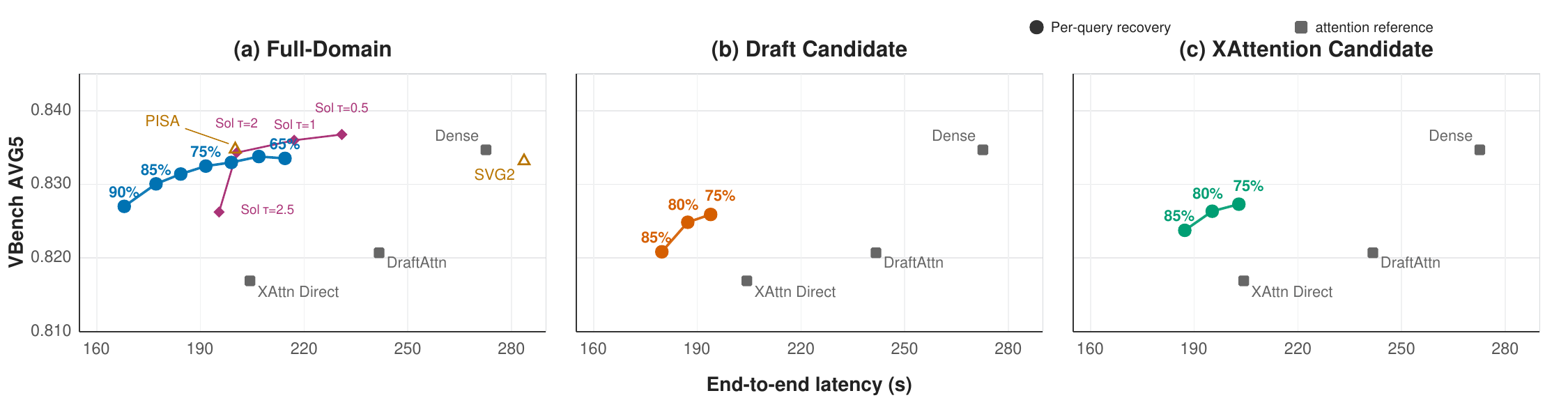}
\caption{\textbf{Pareto results on Wan.} Panels (a)/(b)/(c) show Full-Domain, Draft Candidate, and XAttention Candidate per-query recovery; labels give sparsity. Gray squares denote Dense, DraftAttention, and XAttention; magenta diamonds denote Sol-Attn thresholds.}
\label{fig:recovery-pareto}
\end{figure}

\begin{figure}[t]
\centering
\includegraphics[width=\textwidth]{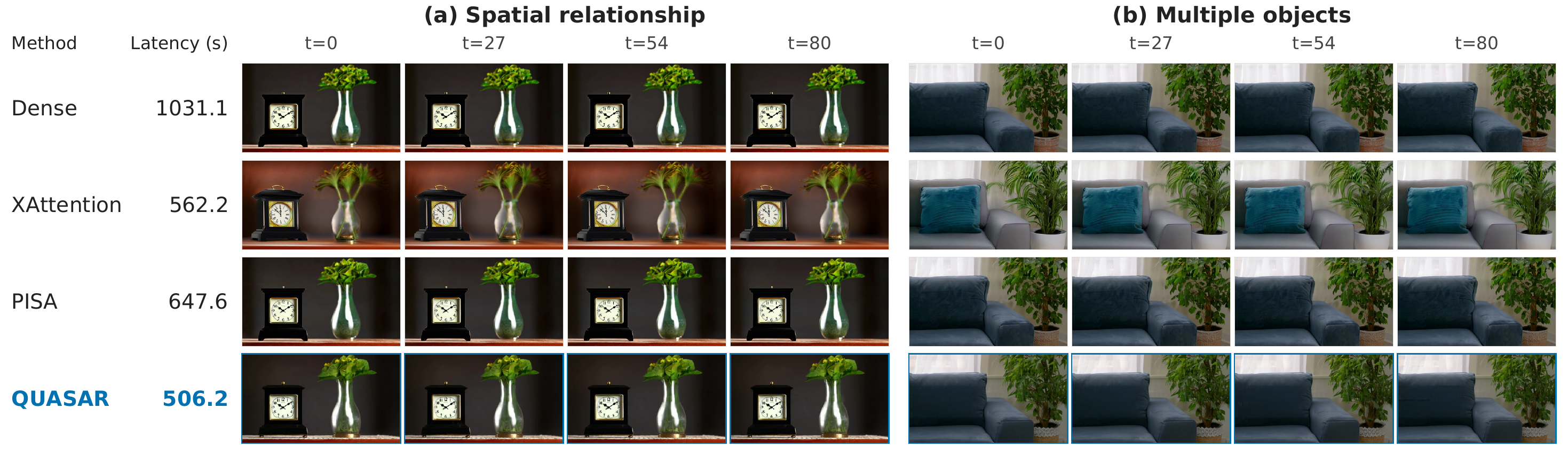}
\caption{\textbf{Qualitative comparisons on Wan at 720p.}
Rows compare Dense, XAttention, PISA, and QUASAR; left labels report mean E2E generation latency in seconds. The two examples are the spatial-relationship and multiple-objects prompts, with frames 0, 27, 54, and 80 shown in each row. QUASAR uses per-query recovery at 91.20\% sparsity with a five-step dense prefix.}
\label{fig:recovery-qualitative}
\end{figure}

At 89.84\% sparsity, Full-Domain per-query recovery raises AVG5 from $0.7926$ without recovery to $0.8270$, a gain of $0.0344$ (Table~\ref{tab:recovery-exact-main}). The controlled operator ablation fixes recorded Q/K/V and exact blocks: Rel-L2 falls from $0.2036$ without recovery to $0.1890$ with $G_{\mathrm{rec}}=1$ and $0.1853$ with per-query recovery. Separately, matched generation raises AVG5 from $0.8121$ to $0.8314$ at an additional $1.681$~s E2E (Table~\ref{tab:recovery-granularity-main}); generation covers $G_{\mathrm{rec}}=1,2,|G_r|$, while Table~\ref{tab:granularity-recorded-tensors} additionally covers $G_{\mathrm{rec}}=4$ on recorded tensors. On recorded H3 tensors, per-query recovery reduces attention-output error relative to $G_{\mathrm{rec}}=1$ recovery (Appendix Table~\ref{tab:granularity-recorded-tensors}). Appendix Table~\ref{tab:dense-output-bound} reports dense-reference bounds. Across the three evaluated per-query sparsity levels (84.77\%, 79.69\%, and 75.00\%), Draft Candidate reaches AVG5 $0.8208$--$0.8259$ at $179.7$--$193.9$~s, while XAttention Candidate reaches $0.8238$--$0.8273$ at $187.3$--$202.9$~s. Figure~\ref{fig:recovery-pareto} shows the broader quality--latency trade-off, and Figure~\ref{fig:recovery-qualitative} provides 720p comparisons among Dense, XAttention, PISA, and QUASAR.

\begin{table}[t]
\centering
\caption{\textbf{Recovery comparisons on Wan 480p.} Exact-only denotes execution without Recovery; Per-query uses per-query Recovery at the same block selection.}
\label{tab:recovery-exact-main}
\scriptsize
\setlength{\tabcolsep}{2.9pt}
\begin{tabular}{@{}llrrrrrr@{}}
\toprule
\textbf{Selection} & \textbf{Sparsity} & \textbf{exact-only AVG5} & \textbf{Per-query AVG5} & \textbf{$\Delta$ } & \textbf{exact-only E2E(s)} & \textbf{Per-query E2E(s)} & \textbf{Speedup} \\
\midrule
Full-Domain & 89.84\% & 0.7926 & {0.8270} & +0.0344 & \textbf{167.832} & \textbf{167.957} & \textbf{1.62$\times$} \\
Draft Candidate & 89.84\% & 0.7803 & 0.8144 & +0.0341 & 172.087 & 173.103 & 1.58$\times$ \\
XAttention Candidate & 89.84\% & 0.7921 & 0.8180 & +0.0259 & 185.114 & 185.697 & 1.47$\times$ \\
Full-Domain & 84.77\% & 0.8058 & \textbf{0.8301} & +0.0243 & 174.524 & 177.155 & 1.54$\times$ \\
Draft Candidate & 84.77\% & 0.8021 & 0.8208 & +0.0187 & 179.061 & 179.731 & 1.52$\times$ \\
XAttention Candidate & 84.77\% & 0.8053 & 0.8238 & +0.0185 & 193.164 & 187.274 & 1.46$\times$ \\
\bottomrule
\end{tabular}
\end{table}

\begin{table}[t]
\centering
\caption{\textbf{Recovery grouping at 79.69\% sparsity.} Rel-L2 fixes recorded Wan Q/K/V and exact blocks; AVG5 and E2E use matched generated videos.}
\label{tab:recovery-granularity-main}
\scriptsize
\begin{tabular}{@{}lrrr@{}}
\toprule
\textbf{$G_{\mathrm{rec}}$} &  \textbf{Rel-L2$\downarrow$} & \textbf{AVG5$\uparrow$} & \textbf{E2E (s)$\downarrow$} \\
\midrule
Exact-only &  0.2036 & 0.8121 & 182.623 \\
$1$ &  0.1890 & 0.8305 & \textbf{182.075} \\
$2$ &  0.1886 & 0.8307 & 184.005 \\
$|G_r|$ &  \textbf{0.1853} & \textbf{0.8314} & 184.304 \\
\bottomrule
\end{tabular}
\end{table}

\label{sec:transfer}
\subsection{Cross-model and cross-deployment transfer}

On MiniMax-H3, Full-Domain selection reaches $1.55\times$ E2E speedup and $0.8306$ AVG5, within $0.0046$ of Dense; XAttention Candidate reaches the same AVG5 at $1.46\times$ (Table~\ref{tab:h3-transfer}). Appendix Figure~\ref{fig:supp-h3-pareto} and Table~\ref{tab:h3-seed42-96} add recovery and seed-42 results. On B200/FA4 with Q256/KV128 geometry, Full-Domain reaches $1.59\times$ speedup at $0.8294$ AVG5 and $1.48\times$ at $0.8300$; XAttention Candidate reaches $1.35\times$ (Table~\ref{tab:b200-wan-transfer}). These runs jointly cover Wan and MiniMax-H3, H200 and B200, Q128/Q256 and KV128 geometries, and FlexAttention, BSA, Magi, and FA4 execution.

\begin{table}[t]
\centering
\caption{\textbf{Wan transfer on B200.} Dense, online Full-Domain, and online XAttention Candidate results.}
\label{tab:b200-wan-transfer}
\scriptsize
\setlength{\tabcolsep}{4pt}
\begin{tabular}{@{}llrrrrr@{}}
\toprule
\textbf{Selected blocks} & \textbf{Recovery} & \textbf{Sparsity$\uparrow$} & \textbf{AVG5$\uparrow$} & \textbf{Dynamic$\uparrow$} & \textbf{E2E (s)$\downarrow$} & \textbf{Speedup$\uparrow$} \\
\midrule
256 (Dense) & -- & 0.0000\% & 0.835334 & 0.500000 & 138.885 & 1.000$\times$ \\
\midrule
\multicolumn{7}{@{}l}{\textit{Full-Domain}} \\
39 & Exact-only & 84.7656\% & 0.7902 & 0.4792 & 87.8477 & 1.581$\times$ \\
39 & per-query & 84.7656\% & 0.8294 & 0.5000 & \textbf{87.1161} & \textbf{1.594$\times$} \\
52 & Exact-only & 79.6875\% & 0.8029 & 0.4896 & 92.3623 & 1.504$\times$ \\
52 & per-query & 79.6875\% & 0.8293 & 0.5104 & 90.5111 & 1.534$\times$ \\
64 & Exact-only & 75.0000\% & 0.8099 & 0.5000 & 95.5474 & 1.454$\times$ \\
64 & per-query & 75.0000\% & \textbf{0.8300} & 0.5104 & 93.7560 & 1.481$\times$ \\
\midrule
\multicolumn{7}{@{}l}{\textit{Online XAttention candidate selection: 156 candidate blocks}} \\
52 & Exact-only & 79.6875\% & 0.8001 & 0.4792 & 104.4595 & 1.330$\times$ \\
52 & per-query & 79.6875\% & 0.8202 & 0.5000 & 102.9974 & 1.348$\times$ \\
\bottomrule
\end{tabular}
\end{table} Appendix~\ref{app:operator-integration} details the integration, and Table~\ref{tab:b200-perquery-recording} reports paired per-query measurements.

\begin{table}[t]
\centering
\caption{\textbf{Cross-model transfer to MiniMax-H3.} All rows use matched prompts and seed 43 without recovery.}
\label{tab:h3-transfer}
\scriptsize
\setlength{\tabcolsep}{4pt}
\begin{tabular}{@{}lrrrrrr@{}}
\toprule
\textbf{Method} & \textbf{Candidate blocks} & \textbf{Selected blocks} & \textbf{Sparsity$\uparrow$} & \textbf{AVG5$\uparrow$} & \textbf{E2E (s)$\downarrow$} & \textbf{Speedup$\uparrow$} \\
\midrule
Dense & 292/292 & 292/292 & 0.00\% & 0.8352 & 155.185 & 1.00$\times$ \\
Full-Domain & 292/292 & 59/292 & 79.79\% & 0.8306 & 100.385 & \textbf{1.55$\times$} \\
XAttention Candidate & 89/292 & 59/292 & 79.79\% & 0.8306 & 106.616 & 1.46$\times$ \\
\bottomrule
\end{tabular}
\end{table}

\subsection{Comparison with PISA-0th and SVG-EAR}
\label{sec:zero-order-comparison}
PISA-0th and SVG-EAR are the closest compensation-based sparse-attention methods. Both apply per-query compensation to unselected regions. QUASAR generalizes the compensation step into an operator with adjustable recovery granularity, composed with candidate selection and multiple exact-attention backends. Table~\ref{tab:zero-order-summary} compares PISA-0th and SVG-EAR with QUASAR using PISA-0th's exact-computation set and recovery rule. With this matched setup, QUASAR reduces the median complete call to 11.422~ms and the E2E time to 201.247~s, versus 12.280~ms and 205.169~s for PISA-0th. With PISA-0th recovery, QUASAR reaches AVG5 0.835210; SVG-EAR reaches 0.834158 at 318.681~s.

\begin{table}[t]
\centering
\caption{\textbf{PISA-0th and SVG-EAR comparison (Wan 480p, 96 prompts).}}
\label{tab:zero-order-summary}
\scriptsize
\setlength{\tabcolsep}{4pt}
\begin{tabular}{@{}lrrrrr@{}}
\toprule
\textbf{Method} & \textbf{Exact ratio} & \textbf{Rel-L2}$\downarrow$ & \textbf{Call (ms)}$\downarrow$ & \textbf{E2E (s)}$\downarrow$ & \textbf{AVG5}$\uparrow$ \\
\midrule
PISA-0th & 20.31\% & 0.175584 & 12.280 & 205.169 & 0.835443 \\
SVG-EAR & 17.08\% & 0.032298 & 38.307 & 318.681 & 0.834158 \\
QUASAR + PISA-0th recovery & 20.31\% & 0.175744 & \textbf{11.422} & \textbf{201.247} & 0.835210 \\
\midrule
\multicolumn{6}{@{}l}{\textit{Matched execution under the same exact-computation set}} \\
\midrule
\textbf{Timing scope} & \multicolumn{2}{@{}l}{\textbf{Executor}} & \textbf{Rel-L2}$\downarrow$ & \multicolumn{2}{@{}r@{}}{\textbf{Call (ms)}$\downarrow$} \\
\midrule
Fixed exact-computation set & \multicolumn{2}{@{}l}{PISA-0th} & 0.175584 & \multicolumn{2}{@{}r@{}}{10.80} \\
Fixed exact-computation set & \multicolumn{2}{@{}l}{QUASAR (Magi)} & 0.175585 & \multicolumn{2}{@{}r@{}}{\textbf{10.73}} \\
With selection & \multicolumn{2}{@{}l}{PISA-0th} & 0.175584 & \multicolumn{2}{@{}r@{}}{12.35} \\
With selection & \multicolumn{2}{@{}l}{QUASAR (Magi)} & 0.175744 & \multicolumn{2}{@{}r@{}}{\textbf{11.48}} \\
\bottomrule
\end{tabular}
\end{table}

The lower panel of Table~\ref{tab:zero-order-summary} isolates the execution difference under the same exact-computation set. With a fixed exact-computation set and selection excluded, the two operators differ by 0.07~ms (10.73 versus 10.80~ms). Including selection, QUASAR completes in 11.48~ms versus 12.35~ms for PISA-0th, a 0.87~ms reduction ($7.0\%$). A paired bootstrap gives an E2E difference of $-3.922$~s (95\% CI $[-3.998,-3.848]$) for QUASAR with PISA-0th recovery versus PISA-0th, entirely below zero. QUASAR lowers the complete execution cost while preserving quality, and its operator additionally provides candidate integration and controllable recovery granularity.

\section{Conclusion}
This paper presents QUASAR, which combines KV-block selection, candidate-set coverage analysis, and recovery from block summaries in a single sparse-attention formulation. The same block-relevance and Top-$K$ rule applies to all mask-valid KV blocks or to an external candidate set; per-query Recovery then estimates the contribution of blocks not computed exactly and merges it with the exact state. The coverage bound separates candidate-set coverage from the induced selection change, and the recovery bound separates value dispersion, mass mismatch, and branch normalization. On Wan2.1, QUASAR reaches up to $2.537\times$ fixed-set attention-call speedup and $2.41\times$ end-to-end speedup at 720p, while preserving generation quality. Recovery improves the quality--latency trade-off across the evaluated sparsity levels, and MiniMax-H3 and B200 validate transfer across models, geometries, backends, and hardware. QUASAR can be used in the design of a high-performance attention operator for video generation or other computationally heavy tasks.

\clearpage
\bibliography{references}
\bibliographystyle{unsrtnat}

\clearpage
\appendix
\small

\section{Reproducibility Statement}
All generation results use fixed prompts, checkpoints, seeds, denoising schedules, and a common pipeline timer for dense and sparse execution. The appendix gives the prompt counts, block geometries, candidate sizes, recovery granularities, and backend settings. The theory sections state the assumptions and proofs for candidate coverage, selected-set change, and recovery error; the numerical validation evaluates these bounds on recorded Q/K/V tensors.

\section{LLM usage}
\label{app:llm-usage}
Large language model assistants were used for language editing and exposition of the recovery analysis. They were not used to generate experimental results, citations, or claims. The authors developed the research idea, problem formulation, method design, experimental plan, and interpretation, and verified the manuscript, derivations, citations, numerical results, and experiments.

\section{Experimental configuration}
\label{app:experimental-protocol}

\paragraph{Models and generation.}
Wan experiments use Wan2.1-T2V-14B in BF16 with 50 denoising steps and 81 frames. The main 480p comparison uses $480\times832$; the high-resolution evaluation uses $720\times1280$. The H200 Wan comparison, candidate-coverage tables, and four-threshold Sol-Attn comparison use 96 prompts and seed 42, with Q128/KV128 geometry. MiniMax-H3 uses the T2VA model in BF16 on H200 with sequence-parallel size four, 50 model evaluations, 124 frames at $1344\times768$, and seed 43. B200 experiments use Wan with seed 42 and Q256/KV128 geometry. Paired comparisons share the checkpoint, prompts, seed, and generation configuration.

\paragraph{Methods and sparsity.}
Full-Domain uses all legal KV blocks; Draft and XAttention Candidate use their candidate sets with the same scorer and selector. When the candidate set is smaller than the legal domain, the reported sparsity is a lower bound on the achieved sparsity. Paired recovery comparisons change only the recovery computation.

\paragraph{Timing.}
E2E is the mean pipeline latency across prompts, measured with the same boundary for dense and sparse runs. It includes candidate construction, block selection, backend conversion, attention, recovery-state construction and merge, and VAE decoding; encoding and warm-up are excluded. Speedups use the matched dense mean from the same table. Operator measurements report CUDA-event medians after warm-up on fixed inputs; the complete-call time includes layout conversion and output restoration.

\paragraph{Metrics and statistics.}
AVG5 and Dynamic Degree follow Section~\ref{sec:experimental-setup}. Recovery comparisons pair the same prompt and seed before aggregation. The 96 prompts cover the 11 VBench dimensions used here. Confidence intervals use 10,000 suite-stratified paired bootstrap samples and report percentile 95\% intervals. The seed-43 evaluation repeats generation independently.

\paragraph{Baselines.}
Sol-Attn uses its SM90 routing, threshold preparation, and correction kernel with $\tau\in\{0.5,1,2,2.5\}$; its first ten of 50 denoising steps and the first layer of later steps use dense attention. PISA uses its official full-recovery configuration with 64-token blocks and exact-block density 0.15, corresponding to $85\%$ sparsity; no bias term is used. SVG2 is the released sparse-video baseline; SVG-EAR is compared separately in Section~\ref{sec:zero-order-comparison}.

\section{Candidate coverage and selected-set error}
\label{app:candidate-coverage}

\subsection{Coverage with always-included blocks}
\label{app:structural-coverage}

Fix a row $r$ and a reference exact-block count $1\leq K\leq N=|\Omega_\Gamma|$, with $F_r$ the Full-Domain Top-$K$ as in Theorem~\ref{thm:candidate-coverage} and $a_{r,(j)}^\Gamma$ the $j$th largest true score. For always-included candidate blocks $H_r\subseteq\Omega_\Gamma$, let
\begin{equation}
U_r=\Omega_\Gamma\setminus H_r,\qquad
S_r^{\mathrm{CC}}=H_r\cup\operatorname{TopK}_{b\in U_r}^{\ell_r}(\widehat a_{r,b}),\qquad
T_r=F_r\setminus H_r,\quad k_r^{\mathrm{res}}=|T_r|.
\end{equation}
The set $T_r$ is the true-score Top-$k_r^{\mathrm{res}}$ of $U_r$. Apply Theorem~\ref{thm:candidate-coverage} and the partial-coverage result below with
$(K,L,F_r,\Omega_\Gamma)\mapsto(k_r^{\mathrm{res}},\ell_r,T_r,U_r)$, using ranks and relative errors within $U_r$. Structural membership guarantees candidate inclusion; the common final Top-$K$ determines exact computation. Any residual missed-block bound $m$ gives $\operatorname{Recall}_r@K\geq1-m/K$ for the full target set. Draft's first-frame and same-frame blocks form $H_r$; its remaining ranking supplies the residual candidates.

\subsection{Proof of candidate coverage}
\label{app:candidate-coverage-proof}
\begin{proof}
Every $b\in F_r$ has $\widehat a_{r,b}\geq a_{r,(K)}^\Gamma+\min_{u\in F_r}e_{r,u}$. Among competitors $c\notin F_r$, at most $L-K-t$ have $a_{r,c}^\Gamma>a_{r,(L-t+1)}^\Gamma$, and at most $t$ have $\delta_{r,c}>\delta_{r,[t+1]}$. Every remaining competitor satisfies
\begin{equation}
\widehat a_{r,c}
\leq a_{r,(L-t+1)}^\Gamma+\min_{u\in F_r}e_{r,u}+\delta_{r,[t+1]}
<a_{r,(K)}^\Gamma+\min_{u\in F_r}e_{r,u}
\leq\widehat a_{r,b}.
\end{equation}
Thus at most $L-K$ competitors can precede any target $b$ in the estimated-score ordering. Including the other $K-1$ targets, at most $L-1$ blocks precede $b$, so every target lies in the estimated-score Top-$L$ and hence in $S_r^{\mathrm{CC}}$. Under the common final score and tie rule, any included target precedes every non-target. Therefore $F_r\cap M_r^{\mathrm{CC}}=F_r\cap S_r^{\mathrm{CC}}$, giving $M_r^{\mathrm{CC}}=F_r$ under complete coverage.
\end{proof}

\subsection{Partial coverage}
\label{app:partial-candidate-coverage}
For $0\leq m<K$, let $F_r^{(m)}$ contain the true-score top $K-m$ blocks. Define
\begin{equation}
\delta_{r,c}^{(m)}=e_{r,c}-\min_{b\in F_r^{(m)}}e_{r,b},\qquad c\notin F_r^{(m)},
\end{equation}
with $\delta_{r,[j]}^{(m)}$ the $j$th largest of these values. For $K\leq L$ and $L+m<N$, if some $t\in\{0,\ldots,L-K+m\}$ satisfies
\begin{equation}
a_{r,(K-m)}^\Gamma-a_{r,(L+m-t+1)}^\Gamma>\delta_{r,[t+1]}^{(m)},
\label{eq:partial-candidate-coverage}
\end{equation}
then $|F_r\setminus M_r^{\mathrm{CC}}|\leq m$ and $\operatorname{Recall}_r@K\geq1-m/K$.

\begin{proof}
Suppose more than $m$ targets are missed. The retention identity above implies that more than $m$ targets are absent from $S_r^{\mathrm{CC}}$, hence from its estimated-score Top-$L$ subset. At least one missing target $b$ belongs to $F_r^{(m)}$, and the estimated-score Top-$L$ contains at least $L-K+m+1$ blocks outside $F_r$, all preceding $b$.
Among blocks outside $F_r$, at most $L-K+m-t$ have true score above $a_{r,(L+m-t+1)}^\Gamma$. At most $t$ have relative error above $\delta_{r,[t+1]}^{(m)}$, since they are a subset of $\Omega_\Gamma\setminus F_r^{(m)}$. Every other such block $c$ satisfies
\begin{equation}
\widehat a_{r,c}
\leq a_{r,(L+m-t+1)}^\Gamma+\min_{u\in F_r^{(m)}}e_{r,u}+\delta_{r,[t+1]}^{(m)}
<a_{r,(K-m)}^\Gamma+\min_{u\in F_r^{(m)}}e_{r,u}
\leq\widehat a_{r,b}.
\end{equation}
Only $L-K+m$ blocks outside $F_r$ can precede $b$, a contradiction.
\end{proof}

\paragraph{Uniform-error specialization.}
If $|e_{r,b}|\leq\epsilon_r$ for all blocks, then every relative error is at most $2\epsilon_r$. Taking $t=0$ recovers the complete-coverage condition $a_{r,(K)}^\Gamma-a_{r,(L+1)}^\Gamma>2\epsilon_r$, and gives the partial-coverage condition
\begin{equation}
a_{r,(K-m)}^\Gamma-a_{r,(L+m+1)}^\Gamma>2\epsilon_r.
\end{equation}
For the same valid $\epsilon_r$, this partial condition uses the allowed number of missed targets to enlarge the comparison rank from $L+1$ to $L+m+1$. A common additive shift of the estimated scores leaves all relative errors unchanged. The factor $2$ is sharp when only a uniform error radius is known: two blocks with errors $-\epsilon_r$ and $+\epsilon_r$ can reverse any positive true-score gap smaller than $2\epsilon_r$.

\paragraph{One-sided refinement.}
Let $T_r^L=\operatorname{TopK}_{b\in\Omega_\Gamma}^{L}(a_{r,b}^\Gamma)$,
$\epsilon_r^-=\max_{b\in F_r}(a_{r,b}^\Gamma-\widehat a_{r,b})_+$, and
$\epsilon_r^+=\max_{c\notin T_r^L}(\widehat a_{r,c}-a_{r,c}^\Gamma)_+$.
If Eq.~\eqref{eq:one-sided-coverage} holds, then for every $b\in F_r$ and $c\notin T_r^L$,
\[
\widehat a_{r,b}\geq a_{r,b}^\Gamma-\epsilon_r^-
\geq a_{r,(K)}^\Gamma-\epsilon_r^-
>a_{r,(L+1)}^\Gamma+\epsilon_r^+
\geq a_{r,c}^\Gamma+\epsilon_r^+
\geq\widehat a_{r,c}.
\]
Thus no block outside the true Top-$L$ can precede a target in the estimated-score order, and the counting argument of Theorem~\ref{thm:candidate-coverage} gives $F_r\subseteq S_r^{\mathrm{CC}}$. Since $\epsilon_r^-\leq\epsilon_r$ and $\epsilon_r^+\leq\epsilon_r$ under a uniform radius, this condition is never looser than the $2\epsilon_r$ condition.

The uniform-error diagnostics in Figure~\ref{fig:candidate-coverage-diagnostics} and Table~\ref{tab:candidate-bound} use the residual radius $\epsilon_r^U=\max_{b\in U_r}|e_{r,b}|$ and the per-block set
\begin{equation}
\mathcal A_r^U=\left\{b\in T_r:
 a_{r,b}^{\Gamma}-a_{r,(\ell_r+1;U_r)}^{\Gamma}\leq2\epsilon_r^U\right\},\qquad
F_r\setminus S_r^{\mathrm{CC}}\subseteq\mathcal A_r^U,\qquad
\operatorname{Recall}_r@K\geq1-\frac{|\mathcal A_r^U|}{K}.
\end{equation}
Here $(j;U_r)$ denotes rank $j$ within $U_r$. Any $b\in T_r\setminus\mathcal A_r^U$ outranks every block outside the true-score top $\ell_r$ in the estimated-score ordering, proving the inclusion. Replacing $2\epsilon_r^U$ by the one-sided sum $\epsilon_r^-+\epsilon_r^+$ in $\mathcal A_r^U$ gives a set that is never larger; Table~\ref{tab:candidate-bound} reports the conservative uniform-error case. For fixed $L$, set $H_r=\varnothing$ and $\ell_r=L$. With the same valid uniform radius, the partial condition above retains every guarantee from this per-block bound: if at least $K-m$ targets exceed $a_{r,(L+1)}^\Gamma+2\epsilon_r$, then $a_{r,(K-m)}^\Gamma-a_{r,(L+m+1)}^\Gamma>2\epsilon_r$ whenever $L+m<N$; otherwise coverage follows from the cardinality bound below.

\paragraph{Remarks.}
When $L=N$ or $L+m\geq N$, coverage follows from the available ranks; when $L=K$, the theorem uses $t=0$. If $|S_r^{\mathrm{CC}}|<K$, all available candidates are selected. Scores are ordered by descending value and ascending block index, which fixes the tie rule used in the proofs.

\subsection{Output error from selected-set changes}
\label{app:candidate-migration-error}

More generally, let $O_i^{\Omega}$ be exact attention over the legal Full-Domain, and let $O_i^{\mathrm{FD}}$ and $O_i^{\mathrm{CC}}$ be exact attention restricted to the corresponding QUASAR exact-computation sets. The total output difference has the exact decomposition
\begin{equation}
O_i^{\Omega}-O_i^{\mathrm{CC}}
=
\bigl(O_i^{\Omega}-O_i^{\mathrm{FD}}\bigr)
+
\bigl(O_i^{\mathrm{FD}}-O_i^{\mathrm{CC}}\bigr),
\label{eq:total-candidate-error-decomposition}
\end{equation}
and hence the norm bound
\begin{equation}
\left\|O_i^{\Omega}-O_i^{\mathrm{CC}}\right\|
\leq
\underbrace{\left\|O_i^{\Omega}-O_i^{\mathrm{FD}}\right\|}_{\text{Full-Domain sparsification error}}
+
\underbrace{\left\|O_i^{\mathrm{FD}}-O_i^{\mathrm{CC}}\right\|}_{\text{output error caused by candidate-induced selected-set changes}}.
\label{eq:total-candidate-error-bridge}
\end{equation}
The Full-Domain sparsification term and the approximation from block summaries are analyzed separately.

For a reference selected set $Y_r$, the disjoint decomposition is

\begin{equation}
    Y_r\setminus M_r^{\mathrm{CC}}
    =
    (Y_r\setminus S_r^{\mathrm{CC}})
    \mathbin{\dot\cup}
    ((Y_r\cap S_r^{\mathrm{CC}})\setminus M_r^{\mathrm{CC}}).
\end{equation}

The exact norm form follows directly from this factorization and is proved in Theorem~\ref{thm:candidate-migration-error}.

Fix $i\in G_r$, and abbreviate the Full-Domain and Candidate-Constrained exact-computation sets as $F=M_{r,K}^{\mathrm{FD}}$ and $C=M_{r,K}^{\mathrm{CC}}$. This section compares exact attention restricted to these selected sets; recovery is analyzed separately in Section~\ref{app:recovery-bound}. For any legal block, define its exact unnormalized attention mass and the mass of a block set by
\begin{equation}
w_{i,b}=\sum_{j\in B_b\cap\mathcal V_r}e^{q_i^\top k_j/\sqrt d},
\qquad
W_i(A)=\sum_{b\in A}w_{i,b}.
\label{eq:migration-block-mass}
\end{equation}
Assume $W_i(F),W_i(C)>0$, and define the block distributions induced by $F$ and $C$
\begin{equation}
p_{i,b}^{F}=\frac{\mathbf 1[b\in F]w_{i,b}}{W_i(F)},
\qquad
p_{i,b}^{C}=\frac{\mathbf 1[b\in C]w_{i,b}}{W_i(C)}.
\label{eq:migration-distributions}
\end{equation}

\begin{theorem}[Output error from changes in the selected blocks]
\label{thm:candidate-migration-error}
Let $\eta_i^{\mathrm{mig}}=\operatorname{TV}(p_i^F,p_i^C)$. Then
\begin{equation}
\eta_i^{\mathrm{mig}}
=\max\left\{
\frac{W_i(F\setminus C)}{W_i(F)},
\frac{W_i(C\setminus F)}{W_i(C)}
\right\}.
\label{eq:migration-tv}
\end{equation}
For $w_{i,b}>0$, let
\begin{equation}
v_{i,b}^{c}=
\frac{\sum_{j\in B_b\cap\mathcal V_r}e^{q_i^\top k_j/\sqrt d}v_j}{w_{i,b}}.
\label{eq:query-dependent-value-centroid}
\end{equation}
If $\eta_i^{\mathrm{mig}}>0$, define
\begin{equation}
\mu_i^+=\frac{1}{\eta_i^{\mathrm{mig}}}
\sum_b\bigl(p_{i,b}^{F}-p_{i,b}^{C}\bigr)_+v_{i,b}^{c},
\qquad
\mu_i^-=\frac{1}{\eta_i^{\mathrm{mig}}}
\sum_b\bigl(p_{i,b}^{C}-p_{i,b}^{F}\bigr)_+v_{i,b}^{c}.
\label{eq:migration-value-means}
\end{equation}
The exact outputs restricted to $F$ and $C$ obey
\begin{equation}
O_i^{\mathrm{FD}}-O_i^{\mathrm{CC}}
=\eta_i^{\mathrm{mig}}(\mu_i^+-\mu_i^-),
\label{eq:migration-output-factorization}
\end{equation}
and therefore admit the exact error characterization
\begin{equation}
\left\|O_i^{\mathrm{FD}}-O_i^{\mathrm{CC}}\right\|_2
=
\eta_i^{\mathrm{mig}}
\left\|\mu_i^+-\mu_i^-\right\|_2.
\label{eq:migration-output-norm}
\end{equation}
A generic value-centroid relaxation is
\begin{equation}
\left\|O_i^{\mathrm{FD}}-O_i^{\mathrm{CC}}\right\|_2
\leq
\eta_i^{\mathrm{mig}}
\max_{\substack{b,c\in F\cup C\\w_{i,b}w_{i,c}>0}}
\left\|v_{i,b}^{c}-v_{i,c}^{c}\right\|_2.
\label{eq:migration-output-bound}
\end{equation}
When $\eta_i^{\mathrm{mig}}=0$, the two outputs are equal.
\end{theorem}

\begin{proof}
On $F\cap C$, both distributions are proportional to the same positive block masses. If $W_i(F)\geq W_i(C)$, then $p_{i,b}^{F}\leq p_{i,b}^{C}$ on the intersection; the inequality reverses when $W_i(F)\leq W_i(C)$. Expanding $\frac12\sum_b|p_{i,b}^{F}-p_{i,b}^{C}|$ over $F\setminus C$, $C\setminus F$, and $F\cap C$, and substituting $W_i(F)=W_i(F\cap C)+W_i(F\setminus C)$ and its counterpart for $C$, yields Eq.~\eqref{eq:migration-tv}. Moreover,
\begin{equation}
O_i^{\mathrm{FD}}-O_i^{\mathrm{CC}}
=\sum_b(p_{i,b}^{F}-p_{i,b}^{C})v_{i,b}^{c}.
\end{equation}
The positive and negative parts of $p_i^F-p_i^C$ each sum to $\eta_i^{\mathrm{mig}}$, giving the exact factorization. Both $\mu_i^+$ and $\mu_i^-$ are convex combinations of the block value centroids, so their distance is at most the diameter in Eq.~\eqref{eq:migration-output-bound}. This is the standard total-variation expectation argument~\cite{gibbs2002probabilitymetrics}, specialized to attention on the selected blocks and retaining the exact value-discrepancy factor as in the Top-$k$ total-variation theory~\cite{tzachristas2025topk} and the cumulant block-sparse analysis~\cite{2607.09052}.
\end{proof}

Complete candidate-set coverage implies $C=F$, so $\eta_i^{\mathrm{mig}}=0$ and the two outputs coincide. Under the shared relevance-and-Top-$K$ rule, every block in $F\cap S_r$ is retained in $C$, hence $F\setminus C=F\setminus S_r$. The always-included-block result therefore gives
\begin{equation}
F\setminus C\subseteq\mathcal A_r^U,
\qquad
\frac{W_i(F\setminus C)}{W_i(F)}
\leq
\frac{W_i(\mathcal A_r^U)}{W_i(F)}.
\label{eq:ambiguity-mass-bound}
\end{equation}
Partial-coverage error thus depends on both the displaced attention mass and the value geometry of the replacement blocks.

\subsection{Coverage calibration}
\label{app:candidate-bound-scope}

Draft calibrates its low-resolution score with a head-wise positive affine map in log-score space, fitted on overlapping Q/K buckets. XAttention uses a positive affine map on its score. Coverage is evaluated on disjoint recorded rows, and Figure~\ref{fig:candidate-coverage-diagnostics} reports score error and selection recall.

Table~\ref{tab:candidate-bound} evaluates the uniform-error case of Theorem~\ref{thm:candidate-coverage} using the per-block set $\mathcal A_r^U$ from Appendix~\ref{app:structural-coverage}. The coverage condition is the fraction satisfying the $2\epsilon_r^U$ criterion, and Recall LB averages the per-block lower bounds. Draft's observed selection recall remains above $99.1\%$.

\begin{table}[H]
\centering
\caption{\textbf{Coverage bounds for Draft.} Coverage condition is the fraction of rows satisfying $2\epsilon_r^U$; Recall LB is the average per-block lower bound.}
\label{tab:candidate-bound}
\scriptsize
\begin{tabular}{@{}lrrrr@{}}
\toprule
Sparsity & Candidate frac. & Coverage condition & Recall LB & Selection recall \\
\midrule
84.77\% & 53.38\% & 0.000000 & 0.318785 & 0.999324 \\
79.69\% & 53.38\% & 0.000000 & 0.280142 & 0.997859 \\
75.00\% & 53.38\% & 0.000000 & 0.253281 & 0.991089 \\
\bottomrule
\end{tabular}
\end{table}

With a $60.94\%$ candidate fraction, XAttention reaches selection recalls of $99.990\%$, $99.980\%$, and $99.965\%$ at $84.77\%$, $79.69\%$, and $75.00\%$ sparsity. The corresponding generation results appear in Table~\ref{tab:appendix-wan-per-query-pareto}.

\subsection{Exact-only control}
Table~\ref{tab:candidate-coverage-exact-only} reports the matched seed-42 exact-only results. Candidate sets follow Appendix~\ref{app:experimental-protocol}.

\begin{table}[H]
\centering
\caption{\textbf{Candidate coverage with exact-only attention.}}
\label{tab:candidate-coverage-exact-only}
\scriptsize
\setlength{\tabcolsep}{1.8pt}
\begin{tabular}{@{}lccccc@{}}
\toprule
\textbf{Candidate} & \multicolumn{3}{c}{\textbf{Candidate analysis}} & \multicolumn{2}{c}{\textbf{Generation}} \\
\cmidrule(lr){2-4}\cmidrule(l){5-6}
& \textbf{Candidate frac.} & \textbf{Sparsity} & \textbf{Selection recall$\uparrow$} & \textbf{AVG5$\uparrow$} & \textbf{E2E (s)$\downarrow$} \\
\midrule
Draft & 53.38\% & 84.77\% & 99.932\% & 0.8021 & 179.061 \\
Draft & 53.38\% & 79.69\% & 99.786\% & 0.8090 & 185.270 \\
Draft & 53.38\% & 75.00\% & 99.109\% & 0.8139 & 192.272 \\
XAttention & 30.47\% & 79.69\% & 99.992\% & 0.8116 & 200.182 \\
XAttention & 40.63\% & 79.69\% & 100.000\% & 0.8124 & 200.247 \\
XAttention & 60.94\% & 79.69\% & 100.000\% & 0.8127 & 200.497 \\
Random & 30.47\% & 79.69\% & 30.389\% & 0.7281 & 183.509 \\
Random & 40.63\% & 79.69\% & 40.554\% & 0.7738 & 183.424 \\
Random & 60.94\% & 79.69\% & 60.956\% & 0.7941 & 183.561 \\
\bottomrule
\end{tabular}
\end{table}

\section{Additional generation results}

\subsection{Quality--latency results}

The Wan tables use H200 and seed 42. Columns Sub, BG, Mot, Aes, Img, and Dyn denote Subject Consistency, Background Consistency, Motion Smoothness, Aesthetic Quality, Imaging Quality, and Dynamic Degree. AVG5 excludes Dyn and uses Img normalized to $[0,1]$; E2E is mean pipeline latency in seconds. At 480p, XAttention uses a $60.94\%$ candidate fraction, while Draft's candidate count varies across query blocks.

\paragraph{Per-query recovery.}
Table~\ref{tab:appendix-wan-per-query-pareto} reports the complete sparsity sweep on 96 prompts. Full-Domain reaches its highest AVG5 at $64.84\%$ sparsity, showing that recovery captures the remaining block contributions. Both candidate methods (Draft and XAttention) improve as more blocks are computed exactly.

\begin{table}[H]
\centering
\caption{\textbf{Wan 480p per-query quality--latency sweep.} Draft and XAttention denote candidate generators.}
\label{tab:appendix-wan-per-query-pareto}
\label{tab:xattention-per-query-exact-sweep}
\scriptsize
\setlength{\tabcolsep}{3.3pt}
\begin{tabular}{@{}lrrrrrrrrr@{}}
\toprule
\textbf{Selection} & \textbf{Sparsity} & \textbf{Sub} & \textbf{BG} & \textbf{Mot} & \textbf{Aes} & \textbf{Img} & \textbf{Dyn} & \textbf{AVG5} & \textbf{E2E (s)} \\
\midrule
Full-Domain & 89.84\% & 0.9576 & 0.9611 & 0.9913 & 0.5400 & 0.6851 & 0.3750 & 0.8270 & \textbf{167.957} \\
Full-Domain & 84.77\% & 0.9613 & 0.9626 & 0.9915 & 0.5492 & 0.6858 & 0.3958 & 0.8301 & 177.155 \\
Full-Domain & 79.69\% & 0.9651 & 0.9665 & 0.9916 & 0.5526 & 0.6813 & 0.4167 & 0.8314 & 184.304 \\
Full-Domain & 75.00\% & 0.9675 & 0.9670 & 0.9916 & 0.5551 & 0.6812 & 0.4167 & 0.8325 & 191.568 \\
Full-Domain & 69.92\% & 0.9684 & 0.9669 & 0.9917 & 0.5575 & 0.6804 & 0.4062 & 0.8330 & 198.947 \\
Full-Domain & 64.84\% & 0.9697 & 0.9685 & 0.9917 & 0.5597 & 0.6793 & 0.4062 & \textbf{0.8338} & 206.919 \\
Full-Domain & 59.77\% & 0.9674 & 0.9682 & 0.9919 & 0.5598 & 0.6804 & 0.4167 & 0.8335 & 214.477 \\
Full-Domain & 54.69\% & 0.9652 & 0.9688 & 0.9919 & 0.5566 & 0.6780 & 0.3854 & 0.8321 & 222.457 \\
\midrule
Draft & 84.77\% & 0.9487 & 0.9565 & 0.9900 & 0.5423 & 0.6667 & 0.4688 & 0.8208 & \textbf{179.731} \\
Draft & 79.69\% & 0.9539 & 0.9604 & 0.9904 & 0.5492 & 0.6704 & 0.4583 & 0.8249 & 187.234 \\
Draft & 75.00\% & 0.9577 & 0.9612 & 0.9906 & 0.5531 & 0.6670 & 0.4479 & \textbf{0.8259} &  193.862 \\
\midrule
XAttention & 84.77\% & 0.9545 & 0.9605 & 0.9909 & 0.5434 & 0.6695 & 0.4583 & 0.8238 & \textbf{187.274} \\
XAttention & 79.69\% & 0.9605 & 0.9610 & 0.9911 & 0.5498 & 0.6694 & 0.4375 & 0.8264 & 195.215 \\
XAttention & 75.00\% & 0.9623 & 0.9638 & 0.9912 & 0.5541 & 0.6652 & 0.4271 & \textbf{0.8273} & 202.928 \\
\bottomrule
\end{tabular}
\end{table}

\begin{figure}[H]
\centering
\includegraphics[width=0.88\textwidth]{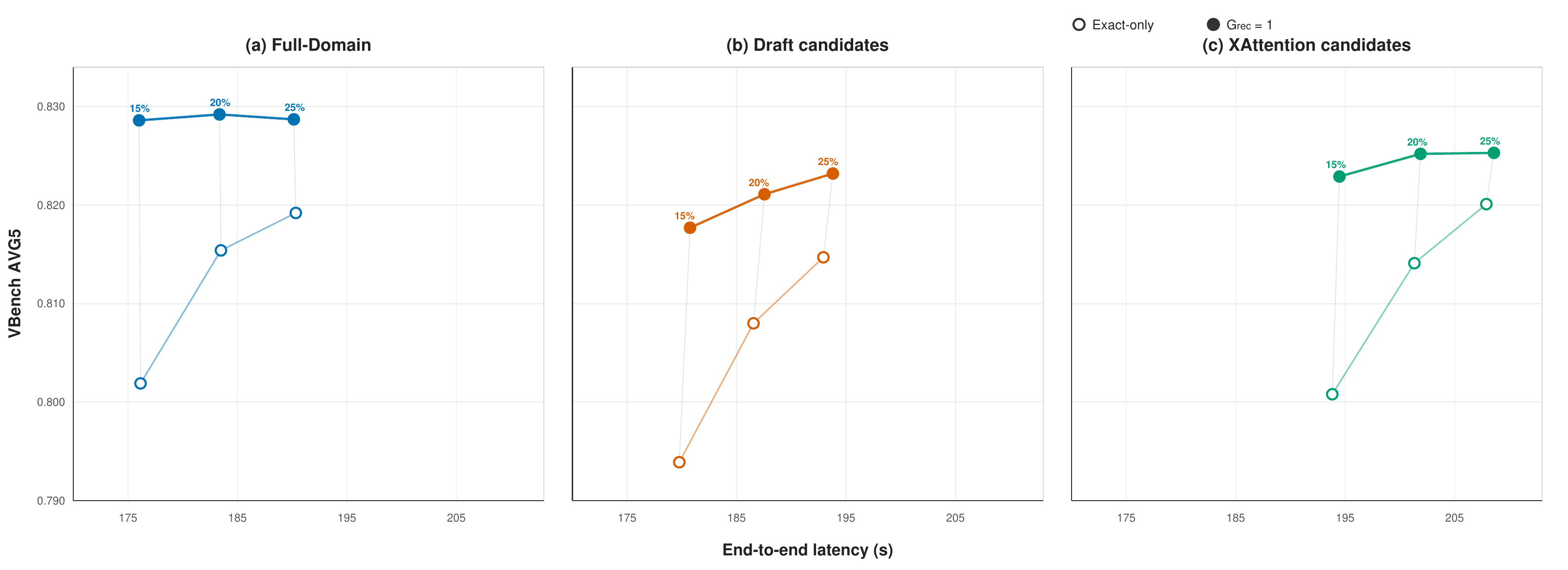}
\caption{\textbf{Independent Wan quality--latency replication.}
The three panels compare matched seed-43 exact-only execution and $G_{\mathrm{rec}}=1$ recovery at 84.77\%, 79.69\%, and 75.00\% sparsity.}
\label{fig:supp-wan-seed43-pareto}
\end{figure}

\paragraph{Recovery across sparsity levels.}
Figure~\ref{fig:supp-wan-seed43-pareto} repeats the recovery comparison with an independent seed. Tables~\ref{tab:appendix-wan-wide-sweep} and~\ref{tab:appendix-wan-xattention-sweep} extend the $G_{\mathrm{rec}}=1$ comparison across eight sparsity levels: $G_{\mathrm{rec}}=1$ improves AVG5 over execution without recovery for every selection method and sparsity shown.

Recovery also improves AVG5 when scoring is restricted to external candidates. At $89.8\%$ sparsity, Draft's AVG5 rises from $0.7803$ to $0.8144$, and XAttention's from $0.7921$ to $0.8180$, with at most $1.1$ s additional E2E latency in either comparison.

\begin{table}[t]
\centering
\caption{\textbf{Wan 480p sparsity sweeps: Full-Domain and Draft.} Recovery rows use $G_{\mathrm{rec}}=1$.}
\label{tab:appendix-wan-wide-sweep}
\scriptsize
\setlength{\tabcolsep}{2.6pt}
\begin{tabular}{@{}lrrrrrrrrr@{}}
\toprule
\textbf{Sparsity (\%)} & \textbf{Recovery} & \textbf{Sub} & \textbf{BG} & \textbf{Mot} & \textbf{Aes} & \textbf{Img} & \textbf{Dyn} & \textbf{AVG5} & \textbf{E2E (s)} \\
\midrule
\multicolumn{10}{@{}l}{\textit{Full-Domain}} \\
89.8 & Exact-only & 0.9219 & 0.9444 & 0.9875 & 0.5158 & 0.5926 & 0.4886 & 0.7924 & 167.544 \\
89.8 & $G_{\mathrm{rec}}=1$ & 0.9576 & 0.9599 & 0.9909 & 0.5309 & 0.6816 & 0.3295 & 0.8242 & 167.424 \\
84.8 & Exact-only & 0.9355 & 0.9522 & 0.9887 & 0.5319 & 0.6194 & 0.5000 & 0.8056 & 174.476 \\
84.8 & $G_{\mathrm{rec}}=1$ & 0.9599 & 0.9614 & 0.9912 & 0.5405 & 0.6880 & 0.3977 & 0.8282 & 177.458 \\
79.7 & Exact-only & 0.9439 & 0.9559 & 0.9899 & 0.5437 & 0.6268 & 0.4773 & 0.8120 & 182.801 \\
79.7 & $G_{\mathrm{rec}}=1$ & 0.9658 & 0.9649 & 0.9916 & 0.5451 & 0.6839 & 0.3750 & 0.8303 & 182.040 \\
75.0 & Exact-only & 0.9526 & 0.9597 & 0.9902 & 0.5520 & 0.6346 & 0.4432 & 0.8178 & 188.506 \\
75.0 & $G_{\mathrm{rec}}=1$ & 0.9688 & 0.9659 & 0.9918 & 0.5535 & 0.6810 & 0.3864 & 0.8322 & 191.944 \\
69.9 & Exact-only & 0.9587 & 0.9618 & 0.9908 & 0.5513 & 0.6426 & 0.4773 & 0.8211 & 196.927 \\
69.9 & $G_{\mathrm{rec}}=1$ & 0.9698 & 0.9677 & 0.9919 & 0.5564 & 0.6801 & 0.3750 & 0.8332 & 196.810 \\
64.8 & Exact-only & 0.9629 & 0.9650 & 0.9910 & 0.5613 & 0.6399 & 0.4318 & 0.8240 & 204.164 \\
64.8 & $G_{\mathrm{rec}}=1$ & 0.9691 & 0.9689 & 0.9917 & 0.5563 & 0.6752 & 0.3864 & 0.8322 & 204.097 \\
59.8 & Exact-only & 0.9655 & 0.9652 & 0.9915 & 0.5604 & 0.6427 & 0.3977 & 0.8250 & 211.614 \\
59.8 & $G_{\mathrm{rec}}=1$ & 0.9701 & 0.9685 & 0.9916 & 0.5610 & 0.6723 & 0.3864 & 0.8327 & 211.480 \\
54.7 & Exact-only & 0.9657 & 0.9669 & 0.9915 & 0.5570 & 0.6448 & 0.4091 & 0.8252 & 218.981 \\
54.7 & $G_{\mathrm{rec}}=1$ & 0.9672 & 0.9682 & 0.9918 & 0.5589 & 0.6705 & 0.3750 & 0.8313 & 218.811 \\
\multicolumn{10}{@{}l}{\textit{Draft Candidate}} \\
89.8 & Exact-only & 0.9064 & 0.9418 & 0.9846 & 0.5010 & 0.5679 & 0.4886 & 0.7803 & \textbf{172.087} \\
89.8 & $G_{\mathrm{rec}}=1$ & 0.9450 & 0.9547 & 0.9893 & 0.5235 & 0.6595 & 0.4091 & 0.8144 & 173.103 \\
84.8 & Exact-only & 0.9309 & 0.9503 & 0.9879 & 0.5294 & 0.6131 & 0.5114 & 0.8023 & 179.088 \\
84.8 & $G_{\mathrm{rec}}=1$ & 0.9483 & 0.9561 & 0.9896 & 0.5387 & 0.6681 & 0.4318 & 0.8202 & 179.493 \\
79.7 & Exact-only & 0.9395 & 0.9527 & 0.9884 & 0.5378 & 0.6293 & 0.4886 & 0.8095 & 185.206 \\
79.7 & $G_{\mathrm{rec}}=1$ & 0.9533 & 0.9592 & 0.9900 & 0.5471 & 0.6730 & 0.4659 & 0.8245 & 188.928 \\
75.0 & Exact-only & 0.9451 & 0.9569 & 0.9894 & 0.5453 & 0.6318 & 0.5114 & 0.8137 & 192.211 \\
75.0 & $G_{\mathrm{rec}}=1$ & 0.9573 & 0.9621 & 0.9906 & 0.5466 & 0.6668 & 0.4091 & 0.8247 & 192.529 \\
69.9 & Exact-only & 0.9509 & 0.9575 & 0.9899 & 0.5476 & 0.6392 & 0.4432 & 0.8170 & 199.065 \\
69.9 & $G_{\mathrm{rec}}=1$ & 0.9619 & 0.9627 & 0.9907 & 0.5534 & 0.6641 & 0.4318 & 0.8265 & 199.981 \\
64.8 & Exact-only & 0.9558 & 0.9614 & 0.9906 & 0.5504 & 0.6397 & 0.4545 & 0.8196 & 206.784 \\
64.8 & $G_{\mathrm{rec}}=1$ & 0.9632 & 0.9644 & 0.9911 & 0.5532 & 0.6623 & 0.3977 & 0.8268 & 207.653 \\
59.8 & Exact-only & 0.9590 & 0.9618 & 0.9909 & 0.5544 & 0.6379 & 0.4318 & 0.8208 & 213.725 \\
59.8 & $G_{\mathrm{rec}}=1$ & 0.9648 & 0.9662 & 0.9913 & 0.5522 & 0.6569 & 0.4091 & 0.8263 & 214.477 \\
54.7 & Exact-only & 0.9620 & 0.9659 & 0.9910 & 0.5560 & 0.6471 & 0.4091 & 0.8244 & 220.694 \\
54.7 & $G_{\mathrm{rec}}=1$ & 0.9668 & 0.9655 & 0.9915 & 0.5538 & 0.6572 & 0.3864 & \textbf{0.8270} & 221.347 \\
\bottomrule
\end{tabular}
\end{table}

\begin{table}[t]
\centering
\caption{\textbf{Wan 480p sparsity sweeps: XAttention.} Recovery rows use $G_{\mathrm{rec}}=1$.}
\label{tab:appendix-wan-xattention-sweep}
\scriptsize
\setlength{\tabcolsep}{2.6pt}
\begin{tabular}{@{}lrrrrrrrrr@{}}
\toprule
\textbf{Sparsity (\%)} & \textbf{Recovery} & \textbf{Sub} & \textbf{BG} & \textbf{Mot} & \textbf{Aes} & \textbf{Img} & \textbf{Dyn} & \textbf{AVG5} & \textbf{E2E (s)} \\
\midrule
\multicolumn{10}{@{}l}{\textit{XAttention Candidate}} \\
89.8 & Exact-only & 0.9212 & 0.9434 & 0.9875 & 0.5145 & 0.5939 & 0.5000 & 0.7921 & \textbf{185.114} \\
89.8 & $G_{\mathrm{rec}}=1$ & 0.9460 & 0.9545 & 0.9900 & 0.5312 & 0.6683 & 0.3977 & 0.8180 & 185.697 \\
84.8 & Exact-only & 0.9353 & 0.9510 & 0.9885 & 0.5321 & 0.6195 & 0.4773 & 0.8053 & 193.164 \\
84.8 & $G_{\mathrm{rec}}=1$ & 0.9535 & 0.9573 & 0.9906 & 0.5409 & 0.6691 & 0.4318 & 0.8223 & 193.886 \\
79.7 & Exact-only & 0.9460 & 0.9565 & 0.9897 & 0.5436 & 0.6302 & 0.4773 & 0.8132 & 200.532 \\
79.7 & $G_{\mathrm{rec}}=1$ & 0.9584 & 0.9619 & 0.9909 & 0.5489 & 0.6607 & 0.4318 & 0.8242 & 201.134 \\
75.0 & Exact-only & 0.9512 & 0.9591 & 0.9902 & 0.5507 & 0.6362 & 0.4432 & 0.8175 & 207.023 \\
75.0 & $G_{\mathrm{rec}}=1$ & 0.9619 & 0.9644 & 0.9913 & 0.5469 & 0.6604 & 0.4091 & 0.8250 & 207.720 \\
69.9 & Exact-only & 0.9584 & 0.9605 & 0.9908 & 0.5532 & 0.6406 & 0.4659 & 0.8207 & 214.506 \\
69.9 & $G_{\mathrm{rec}}=1$ & 0.9643 & 0.9656 & 0.9913 & 0.5549 & 0.6649 & 0.4091 & 0.8282 & 215.197 \\
64.8 & Exact-only & 0.9635 & 0.9644 & 0.9909 & 0.5584 & 0.6384 & 0.4432 & 0.8231 & 221.877 \\
64.8 & $G_{\mathrm{rec}}=1$ & 0.9648 & 0.9651 & 0.9915 & 0.5576 & 0.6572 & 0.4205 & 0.8273 & 222.555 \\
59.8 & Exact-only & 0.9662 & 0.9650 & 0.9915 & 0.5578 & 0.6453 & 0.3864 & 0.8252 & 229.261 \\
59.8 & $G_{\mathrm{rec}}=1$ & 0.9655 & 0.9665 & 0.9916 & 0.5535 & 0.6607 & 0.3977 & \textbf{0.8276} & 229.907 \\
54.7 & Exact-only & 0.9660 & 0.9661 & 0.9916 & 0.5572 & 0.6432 & 0.3977 & 0.8248 & 236.948 \\
54.7 & $G_{\mathrm{rec}}=1$ & 0.9653 & 0.9663 & 0.9918 & 0.5521 & 0.6545 & 0.3523 & 0.8260 & 237.651 \\
\bottomrule
\end{tabular}
\end{table}

\begin{figure}[t]
\centering
\includegraphics[width=0.88\textwidth]{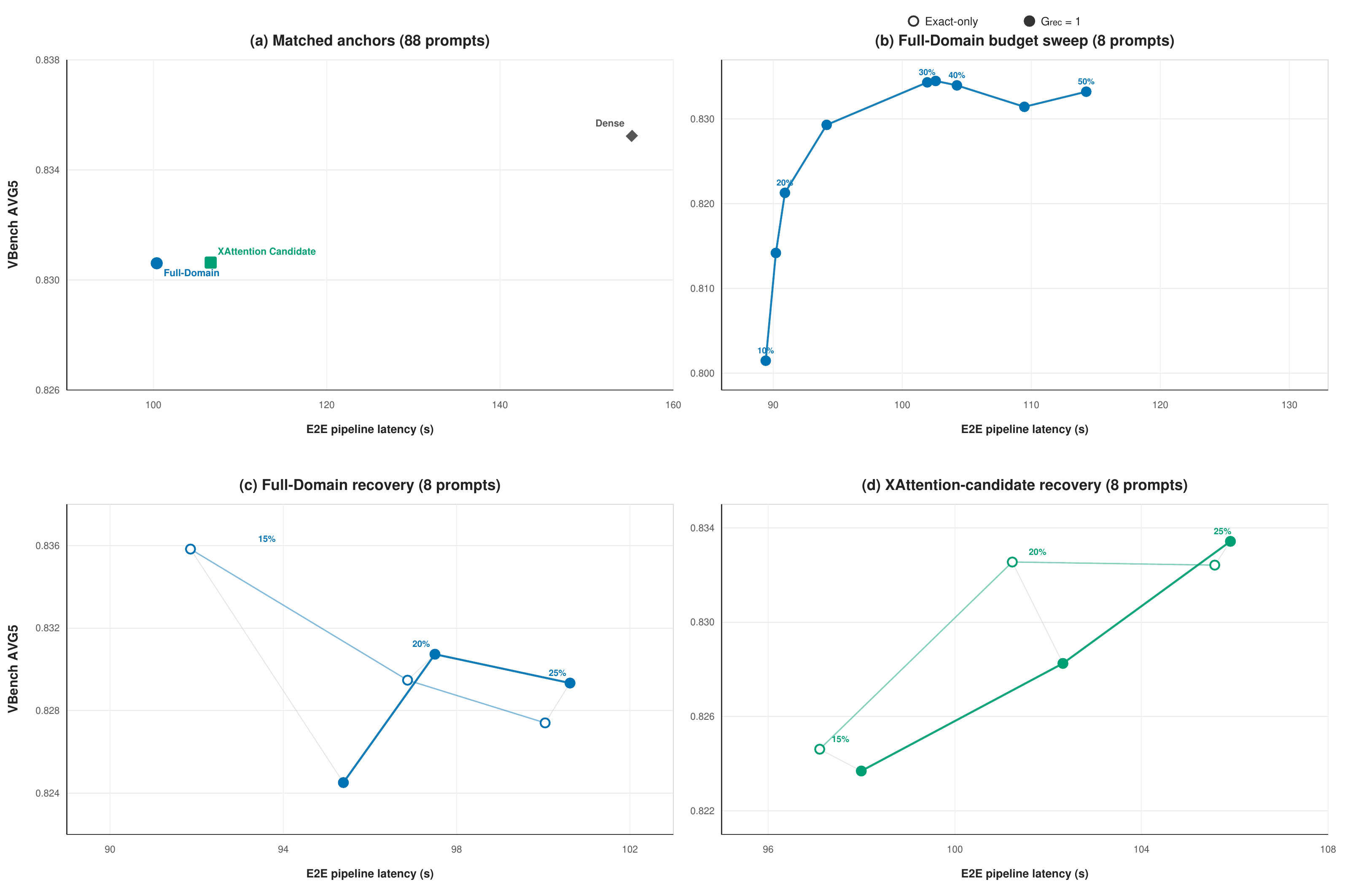}
\caption{\textbf{Quality--latency results on MiniMax-H3.}
(a) Seed-43 matched Dense and sparse anchors. (b) Full-Domain sparsity sweep. (c) Full-Domain recovery pairs. (d) XAttention-candidate recovery pairs.}
\label{fig:supp-h3-pareto}
\end{figure}

\paragraph{Cross-model recovery.}
Figure~\ref{fig:supp-h3-pareto} extends the quality--latency analysis to MiniMax-H3, complementing the transfer results in Table~\ref{tab:h3-transfer}. The paired panels compare each selection method with and without recovery at three sparsity levels; the wider Full-Domain sweep covers additional settings.

\paragraph{High-resolution generation.}
Table~\ref{tab:appendix-wan-720p-sweep} reports the 720p evaluation on 96 prompts. Per-query recovery improves Full-Domain AVG5 over $G_{\mathrm{rec}}=1$ at all three shared sparsities, by 0.0057, 0.0038, and 0.0037 at 2.23\%, 2.69\%, and 2.78\% higher E2E. Table~\ref{tab:paired-720p} reports paired differences; the per-query versus $G_{\mathrm{rec}}=1$ intervals are entirely above zero. The sequence has 75,600 tokens and 591 KV blocks of size 128; XAttention uses 354 candidate blocks. Dense-prefix schedules use FA3 dense attention, and their cost is included in E2E. Table~\ref{tab:appendix-dense-prefix-sweep} reports the prefix ablation. Speedup uses the matched dense latency of $1031.087$ s.

\begin{table}[t]
\centering
\caption{\textbf{Wan 720p quality and latency.} (a) Full-Domain, (b) Candidate-Constrained, (c) matched baselines.}
\label{tab:appendix-wan-720p-sweep}
\scriptsize
\setlength{\tabcolsep}{2.6pt}
\begin{tabular}{@{}llrrrrrrrrr@{}}
\toprule
\multicolumn{11}{@{}l}{\textbf{(a) QUASAR 720p sweep: Full-Domain recovery}} \\
\textbf{Recovery} & \textbf{Sparsity} & \textbf{Sub} & \textbf{BG} & \textbf{Mot} & \textbf{Aes} & \textbf{Img} & \textbf{Dyn} & \textbf{AVG5} & \textbf{E2E (s)} & \textbf{Speedup} \\
\midrule
$G_{\mathrm{rec}}=1$ & 93.40\% & 0.9332 & 0.9533 & 0.9869 & 0.5247 & 0.6809 & 0.5833 & 0.8158 & \textbf{419.344} & \textbf{2.46$\times$} \\
$G_{\mathrm{rec}}=1$ & 91.20\% & 0.9368 & 0.9525 & 0.9867 & 0.5332 & 0.6838 & 0.5833 & 0.8186 & 435.907 & 2.37$\times$ \\
$G_{\mathrm{rec}}=1$ & 89.17\% & 0.9319 & 0.9532 & 0.9862 & 0.5414 & 0.6922 & 0.5938 & 0.8210 & 452.561 & 2.28$\times$ \\
Per-query, 2-step prefix & 93.40\% & 0.9404 & 0.9552 & 0.9875 & 0.5438 & 0.6666 & 0.5833 & 0.8187 & 453.117 & 2.28$\times$ \\
Per-query, 2-step prefix & 91.20\% & 0.9396 & 0.9542 & 0.9877 & 0.5528 & 0.6773 & 0.5729 & 0.8223 & 471.249 & 2.19$\times$ \\
Per-query, 2-step prefix & 89.17\% & 0.9415 & 0.9556 & 0.9874 & 0.5545 & 0.6815 & 0.5625 & 0.8241 & 487.995 & 2.11$\times$ \\
Per-query, 5-step prefix & 93.40\% & 0.9442 & 0.9546 & 0.9883 & 0.5453 & 0.6692 & 0.5625 & 0.8203 & 489.139 & 2.11$\times$ \\
Per-query, 5-step prefix & 91.20\% & 0.9449 & 0.9566 & 0.9884 & 0.5533 & 0.6718 & 0.5313 & 0.8230 & 506.179 & 2.04$\times$ \\
Per-query, 5-step prefix & 89.17\% & 0.9454 & 0.9584 & 0.9885 & 0.5591 & 0.6772 & 0.5417 & 0.8257 & 521.906 & 1.98$\times$ \\
Per-query, no prefix & 93.40\% & 0.9360 & 0.9573 & 0.9875 & 0.5441 & 0.6825 & 0.5729 & 0.8215 & 428.712 & 2.41$\times$ \\
Per-query, no prefix & 91.20\% & 0.9342 & 0.9548 & 0.9870 & 0.5440 & 0.6920 & 0.5938 & 0.8224 & 447.636 & 2.30$\times$ \\
Per-query, no prefix & 89.17\% & 0.9340 & 0.9538 & 0.9862 & 0.5522 & 0.6972 & 0.5938 & \textbf{0.8247} & 465.129 & 2.22$\times$ \\
\midrule
\multicolumn{11}{@{}l}{\textbf{(b) Candidate-Constrained per-query recovery}} \\
\textbf{Candidate} & \textbf{Sparsity} & \textbf{Sub} & \textbf{BG} & \textbf{Mot} & \textbf{Aes} & \textbf{Img} & \textbf{Dyn} & \textbf{AVG5} & \textbf{E2E (s)} & \textbf{Speedup} \\
\midrule
Draft (0.75), +5 & 93.40\% & 0.9157 & 0.9437 & 0.9837 & 0.5172 & 0.6404 & 0.5729 & 0.8001 & 497.701 & 2.072$\times$ \\
Draft (0.75), +5 & 91.20\% & 0.9033 & 0.9403 & 0.9838 & 0.5240 & 0.6493 & 0.5208 & 0.8001 & 514.480 & 2.004$\times$ \\
XAttention, +5 & 93.40\% & 0.9401 & 0.9545 & 0.9880 & 0.5441 & 0.6669 & 0.5833 & 0.8187 & 502.912 & 2.050$\times$ \\
XAttention, +5 & 91.20\% & 0.9428 & 0.9567 & 0.9882 & 0.5561 & 0.6696 & 0.5521 & 0.8227 & 519.946 & 1.983$\times$ \\
Draft (0.75) & 89.17\% & 0.8697 & 0.9251 & 0.9802 & 0.5121 & 0.6496 & 0.5313 & 0.7873 & 474.398 & 2.173$\times$ \\
XAttention & 89.17\% & 0.9118 & 0.9460 & 0.9840 & 0.5434 & 0.6850 & 0.6458 & 0.8140 & 480.407 & 2.146$\times$ \\
Draft (0.5) & 89.17\% & 0.9150 & 0.9453 & 0.9856 & 0.5441 & 0.6900 & 0.5521 & 0.8160 & 475.866 & 2.167$\times$ \\
\midrule
\multicolumn{11}{@{}l}{\textbf{(c) Matched 720p baselines}} \\
\textbf{Method} & \textbf{Sparsity} & \textbf{Sub} & \textbf{BG} & \textbf{Mot} & \textbf{Aes} & \textbf{Img} & \textbf{Dyn} & \textbf{AVG5} & \textbf{E2E (s)} & \textbf{Speedup} \\
\midrule
FA3 Dense & 0.00\% & 0.9517 & 0.9592 & 0.9875 & 0.5620 & 0.6738 & 0.5104 & 0.8268 & 1031.087 & 1.00$\times$ \\
DraftAttention & 75.00\% & 0.8985 & 0.9366 & 0.9806 & 0.5423 & 0.6462 & 0.6875 & 0.8009 & 664.637 & 1.55$\times$ \\
XAttention & 80.03\% & 0.8940 & 0.9358 & 0.9806 & 0.5339 & 0.6342 & 0.6563 & 0.7957 & 562.209 & 1.83$\times$ \\
Sol-Attn ($\tau=2$) & 88.52\% & 0.9486 & 0.9614 & 0.9884 & 0.5585 & 0.6789 & 0.5313 & 0.8272 & 584.440 & 1.76$\times$ \\
PISA (density${}=0.15$) & 85.16\% & 0.9488 & 0.9594 & 0.9880 & 0.5639 & 0.6791 & 0.5104 & 0.8279 & 647.646 & 1.59$\times$ \\
SVG2 & 89.36\% & 0.9479 & 0.9584 & 0.9870 & 0.5586 & 0.6696 & 0.4688 & 0.8243 & 882.280 & 1.17$\times$ \\
\bottomrule
\end{tabular}
\end{table}

\begin{table}[H]
\centering
\caption{\textbf{Paired 720p AVG5 differences.} Shared denotes $G_{\mathrm{rec}}=1$, one state per query block. Intervals use 10,000 paired bootstrap samples.}
\label{tab:paired-720p}
\scriptsize
\setlength{\tabcolsep}{3pt}
\begin{tabular}{@{}lrrrr@{}}
\toprule
\textbf{Exact blocks} & \textbf{$\Delta$AVG5 (per-query $-$ dense)} & \textbf{95\% CI} & \textbf{$\Delta$AVG5 (per-query $-$ shared)} & \textbf{95\% CI} \\
\midrule
39 & $-0.005331$ & $[-0.010760,-0.000056]$ & $+0.005718$ & $[+0.002889,+0.008616]$ \\
52 & $-0.004436$ & $[-0.009610,+0.000599]$ & $+0.003794$ & $[+0.000703,+0.007045]$ \\
64 & $-0.002166$ & $[-0.007334,+0.002922]$ & $+0.003662$ & $[+0.001096,+0.006285]$ \\
\bottomrule
\end{tabular}
\end{table}

\begin{table}[H]
\centering
\caption{\textbf{Dense-prefix ablation at Wan 720p (seed 42).}}
\label{tab:appendix-dense-prefix-sweep}
\scriptsize
\setlength{\tabcolsep}{2.6pt}
\resizebox{\textwidth}{!}{%
\begin{tabular}{@{}crrrrrrrrrr@{}}
\toprule
\textbf{Dense-prefix steps} & \multicolumn{3}{c}{\textbf{$K=39$}} & \multicolumn{3}{c}{\textbf{$K=52$}} & \multicolumn{3}{c}{\textbf{$K=64$}} \\
& \textbf{AVG5} & \textbf{E2E (s)} & \textbf{Speedup} & \textbf{AVG5} & \textbf{E2E (s)} & \textbf{Speedup} & \textbf{AVG5} & \textbf{E2E (s)} & \textbf{Speedup} \\
\midrule
0 & 0.8215 & 428.712 & 2.41$\times$ & 0.8224 & 447.636 & 2.30$\times$ & 0.8247 & 465.129 & 2.22$\times$ \\
2 & 0.8187 & 453.117 & 2.28$\times$ & 0.8223 & 471.249 & 2.19$\times$ & 0.8241 & 487.995 & 2.11$\times$ \\
5 & 0.8203 & 489.139 & 2.11$\times$ & 0.8230 & 506.179 & 2.04$\times$ & 0.8230 & 521.906 & 1.98$\times$ \\
8 & 0.8233 & 524.771 & 1.96$\times$ & 0.8249 & 540.683 & 1.91$\times$ & 0.8259 & 555.471 & 1.86$\times$ \\
10 & 0.8231 & 559.236 & 1.84$\times$ & 0.8254 & 571.407 & 1.80$\times$ & 0.8256 & 581.302 & 1.77$\times$ \\
\bottomrule
\end{tabular}
}
\end{table}

\subsection{Semantic and temporal metrics}
\label{app:semantic-temporal}

Overall Consistency measures prompt--video semantic alignment and Temporal Flickering measures frame-to-frame stability; both use the same 96 prompts per resolution and higher is better. QUASAR Full-Domain has the highest Overall Consistency at both resolutions and exceeds Dense on Temporal Flickering at 720p. Full-KV recovery brings both candidate methods to 0.985043 and 0.985172 on Temporal Flickering.

\begin{table}[H]
\centering
\caption{\textbf{Overall Consistency and Temporal Flickering (96 prompts).}}
\label{tab:semantic-metrics}
\scriptsize
\setlength{\tabcolsep}{4pt}
\begin{tabular}{@{}lrrrr@{}}
\toprule
& \multicolumn{2}{c}{\textbf{Overall Consistency}$\uparrow$} & \multicolumn{2}{c}{\textbf{Temporal Flickering}$\uparrow$} \\
\textbf{Method} & \textbf{480p} & \textbf{720p} & \textbf{480p} & \textbf{720p} \\
\midrule
Dense & 0.239064 & 0.231859 & 0.986623 & 0.976967 \\
DraftAttention & 0.244434 & 0.238015 & 0.981781 & 0.966697 \\
XAttention & 0.243093 & 0.239617 & 0.981148 & 0.954936 \\
Sol-Attn & 0.241409 & 0.235177 & \textbf{0.987118} & \textbf{0.979474} \\
PISA & 0.242757 & 0.234449 & 0.986564 & 0.976646 \\
SVG2 & 0.239617 & 0.233129 & 0.986468 & 0.976740 \\
QUASAR Full-Domain K39 & \textbf{0.244452} & 0.242116 & 0.985091 & 0.978825 \\
QUASAR Full-Domain K52 & 0.243541 & \textbf{0.242479} & 0.985037 & 0.977326 \\
\bottomrule
\end{tabular}
\end{table}

Table~\ref{tab:semantic-candidate} adds the candidate methods and the PISA-0th/SVG-EAR comparison. Full-KV recovery raises Temporal Flickering for Draft from 0.982694 to 0.985043 and for XAttention from 0.983649 to 0.985172, matching or exceeding the Full-Domain K52 reference 0.985037.

\begin{table}[H]
\centering
\caption{\textbf{Candidate methods and PISA-0th/SVG-EAR comparison (Wan 480p, 96 prompts).}}
\label{tab:semantic-candidate}
\scriptsize
\setlength{\tabcolsep}{4pt}
\begin{tabular}{@{}lrr@{}}
\toprule
\textbf{Method} & \textbf{Overall Consistency$\uparrow$} & \textbf{Temporal Flickering$\uparrow$} \\
\midrule
Draft Candidate & \textbf{0.243702} & 0.985043 \\
XAttention Candidate & 0.242885 & \textbf{0.985172} \\
PISA-0th & 0.241059 & 0.986855 \\
SVG-EAR & 0.238882 & 0.986569 \\
QUASAR + PISA-0th recovery & 0.241478 & 0.986861 \\
\bottomrule
\end{tabular}
\end{table}

\section{Design comparison with PISA-0th and SVG-EAR}
\label{app:zero-order-details}
Table~\ref{tab:zero-order-algorithm} compares the design axes of the three methods.

\begin{table}[H]
\centering
\caption{\textbf{Design comparison with PISA-0th and SVG-EAR.}}
\label{tab:zero-order-algorithm}
\scriptsize
\begin{tabular}{@{}p{0.18\textwidth}p{0.22\textwidth}p{0.22\textwidth}p{0.28\textwidth}@{}}
\toprule
\textbf{Axis} & \textbf{PISA-0th} & \textbf{SVG-EAR} & \textbf{QUASAR} \\
\midrule
Selection domain & PISA routing score & Clustering with error-guided routing & Full-Domain or Candidate, with mean-pooled Q/K Top-$K$ \\
Recovery representation & Exact plus summary compensation & Value-centroid compensation & Block summary with exact/recovery state merge (Eq.~\ref{eq:main-exact-branch-mixture}) \\
Query sharing & Per query & Per query & $G_{\mathrm{rec}}=1$, $2$, or per query \\
Recovery granularity & Per query & Per query & $G_{\mathrm{rec}}=1/2/|G_r|$ (Appendix~\ref{app:recovery-operator-design}) \\
Execution composition & PISA-specific path & Cluster/reorder with FlashInfer or Triton & Candidate, exact executor, and backend decoupled \\
\bottomrule
\end{tabular}
\end{table}

\section{Operator efficiency}

\subsection{Integration and measured costs}
\label{app:operator-integration}

The candidate generator returns logical KV-block indices for each query block. The common scorer pools Q/K, evaluates only the supplied candidates, and selects $M_r$; the remaining candidate blocks form $R_r$. The backend executes $M_r$ in one exact-attention call and returns the per-query numerator and denominator. Recovery builds one block summary per valid block and merges its state with the exact state in FP32. The interface therefore requires only block indices from the candidate generator and an exact-attention call from the backend.

Table~\ref{tab:recording-operator-components} measures these components on recorded Wan Q/K/V with all 40 heads, $d=128$, Q128/KV128 geometry, $K=52$, and per-query recovery. Times are CUDA-event medians after warm-up. Scoring includes Q/K pooling and Top-$K$ selection; candidate generation includes the generator's scoring and index construction. Peak memory is the incremental allocation during one warmed call.

\begin{table}[H]
\centering
\caption{\textbf{Component costs on recorded Wan attention (H200/Magi).} Times are milliseconds. Share is scoring-and-selection time divided by the attention-call time. Memory vs.\ dense is the peak incremental allocation relative to a matched dense call.}
\label{tab:recording-operator-components}
\scriptsize
\setlength{\tabcolsep}{3pt}
\begin{tabular}{@{}llrrrrrr@{}}
\toprule
Resolution & Selection & Candidate generation & Scoring + selection & Share (\%) & Attention call & Peak memory (MiB) & Memory vs.\ dense (\%) \\
\midrule
480p & Full-Domain & --- & 0.417 & 3.87 & 10.762 & 1334.1 & 69.3 \\
480p & Draft Candidate & 0.675 & 0.400 & 3.42 & 11.717 & 1345.4 & 69.9 \\
480p & XAttention Candidate & 1.094 & 0.381 & 3.19 & 11.928 & 1338.4 & 69.5 \\
720p & Full-Domain & --- & 1.121 & 4.03 & 27.839 & 3114.3 & 70.1 \\
720p & Draft Candidate & 2.302 & 1.201 & 3.96 & 30.324 & 3172.4 & 71.4 \\
720p & XAttention Candidate & 3.800 & 1.135 & 3.57 & 31.841 & 3129.7 & 70.5 \\
\bottomrule
\end{tabular}
\end{table}

Table~\ref{tab:cross-model-scorer-cost} repeats the measurement on MiniMax-H3/H200 and Wan/B200. H3 uses 180 video blocks and a 419-token text/audio prefix; Wan/B200 uses Q256/KV128 geometry. Scoring and selection accounts for $2.13$--$2.40\%$ of H3 calls and $5.33$--$6.61\%$ of FA4 calls.

\begin{table}[H]
\centering
\caption{\textbf{Full-Domain scoring and selection across models and backends.} Times are milliseconds. Selected/legal gives the exact-block count and the number of legal video KV blocks.}
\label{tab:cross-model-scorer-cost}
\scriptsize
\begin{tabular}{@{}llrrrr@{}}
\toprule
Model / GPU / backend & Step/layer & Selected/legal & Scoring + selection & Attention call & Share (\%) \\
\midrule
MiniMax-H3 / H200 / Magi & Step 0/layer 0 & 36/180 & 0.171 & 7.292 & 2.34 \\
 & Step 0/layer 0 & 45/180 & 0.172 & 8.089 & 2.13 \\
 & Step 1/layer 25 & 36/180 & 0.170 & 7.090 & 2.40 \\
 & Step 1/layer 25 & 45/180 & 0.170 & 7.944 & 2.15 \\
\midrule
Wan / B200 / FA4 & Step 34/layer 14 & 39/256 & 0.292 & 4.410 & 6.61 \\
 & Step 34/layer 14 & 52/256 & 0.315 & 5.205 & 6.06 \\
 & Step 34/layer 14 & 64/256 & 0.323 & 6.068 & 5.33 \\
\bottomrule
\end{tabular}
\end{table}

For $H$ heads, $N$ tokens, head dimension $d$, and $B=\lceil N/B_{\mathrm{KV}}\rceil$ KV blocks, recovery stores $O(HBd)$ block summaries and $O(B)$ valid-token counts per head. Candidate metadata scales as $O(HB_qL)$ for $B_q$ query blocks and candidate capacity $L$; the Full-Domain scorer uses $O(HB_qB)$ scores. The implementation avoids materializing an $N\times N$ attention matrix.

At a fixed exact-computation set, the complete attention call falls from 57.738 ms for dense FlexAttention to 12.651 ms for FlexAttention and 11.949 ms for Magi at 79.69\% sparsity (Table~\ref{tab:appendix-operator-backends}). FlexAttention and Magi agree with their reference execution within $4.47\times10^{-4}$--$4.67\times10^{-4}$ relative L2.

\begin{table}[H]
\centering
\caption{\textbf{Operator analysis at fixed selected blocks across backends.} Rel-L2 is relative to FA3 Dense.}
\label{tab:appendix-operator-backends}
\scriptsize
\setlength{\tabcolsep}{3.5pt}
\resizebox{\textwidth}{!}{%
\begin{tabular}{@{}llcrrrrrr@{}}
\toprule
\textbf{Backend} & \textbf{Selected set} & \textbf{Sparsity} & \textbf{Kernel (ms)} & \textbf{Kernel speedup} & \textbf{Attention call (ms)} & \textbf{Call speedup} & \textbf{vs.\ FA3} & \textbf{Rel-L2} \\
\midrule
FlexAttention & Dense & 0.00\% & 57.896 & 1.000$\times$ & 57.738 & 1.000$\times$ & -- & 0.00109 \\
FlexAttention & Full-Domain & 79.69\% & 11.654 & 4.968$\times$ & 12.651 & 4.564$\times$ & 2.272$\times$ & 0.22306 \\
FlexAttention & XAttention Candidate & 79.69\% & 11.763 & 4.922$\times$ & 12.919 & 4.469$\times$ & 2.225$\times$ & 0.22306 \\
BSA & Full-Domain & 79.69\% & 13.548 & 4.273$\times$ & 14.611 & 3.952$\times$ & 1.956$\times$ & 0.22307 \\
BSA & XAttention Candidate & 79.69\% & 13.734 & 4.216$\times$ & 15.072 & 3.831$\times$ & 1.896$\times$ & 0.22307 \\
Magi & Full-Domain & 79.69\% & 10.176 & \textbf{5.689$\times$} & 11.949 & \textbf{4.832$\times$} & \textbf{2.537$\times$} & 0.22306 \\
Magi & XAttention Candidate & 79.69\% & 10.262 & \textbf{5.642$\times$} & 12.032 & \textbf{4.799$\times$} & \textbf{2.519$\times$} & 0.22306 \\
FlexAttention & Draft Candidate & 79.69\% & 11.614 & 4.985$\times$ & 12.632 & 4.571$\times$ & 2.246$\times$ & 0.22311 \\
\bottomrule
\end{tabular}%
}
\end{table}

\subsection{Recovery operators across query granularities}
\label{app:recovery-operator-design}

\paragraph{Shared formulation.}
The $G_{\mathrm{rec}}=1$, $2$, and $|G_r|$ configurations share the selection domain $D_r$, exact-computation set $M_r$, recovery set $R_r$, and selected-block count from Section 3.1; they differ only in how many queries share each recovery state. Using $\bar k_b$, $n_b$, and $V_b^\Sigma$ from Section 3.2, write $\bar v_b=V_b^\Sigma/n_b$. For the partition and group score in Eq.~\eqref{eq:group-recovery-partition}, every $b\in R_r$ is represented by a summary logit $\rho_{r,g,b}+\log n_b$ and value vector $\bar v_b$. Its online-softmax state is
\begin{equation}
\begin{split}
m^R_{r,g}&=\max_{b\in R_r}\rho_{r,g,b},\\
\ell^R_{r,g}&=\sum_{b\in R_r}n_b
  \exp(\rho_{r,g,b}-m^R_{r,g}),\\
c^R_{r,g}&=\sum_{b\in R_r}n_b
  \exp(\rho_{r,g,b}-m^R_{r,g})\bar v_b .
\end{split}
\label{eq:app-recovery-group-state}
\end{equation}
Given the exact state $(m_i^M,\ell_i^M,c_i^M)$, the two states are combined in FP32 with
$m_i=\max(m_i^M,m^R_{r,g(i)})$,
\begin{equation}
\begin{split}
\ell_i={}&e^{m_i^M-m_i}\ell_i^M+
e^{m^R_{r,g(i)}-m_i}\ell^R_{r,g(i)},\\
c_i={}&e^{m_i^M-m_i}c_i^M+
e^{m^R_{r,g(i)}-m_i}c^R_{r,g(i)},\qquad
\widehat O_i=c_i/\ell_i .
\end{split}
\label{eq:app-recovery-stable-merge}
\end{equation}

\paragraph{Shared recovery states.}
With $G_{\mathrm{rec}}=1$, one query-block mean and one recovery state are reused by every valid query in the block. With $G_{\mathrm{rec}}=2$, the same $D_r$ and $M_r$ are retained, while recovery scoring is partitioned into two Q64 groups; the final group uses the actual valid query count. Both configurations merge the recovery state with the exact state in one step.

\paragraph{Per-query recovery.}
Per-query recovery uses $G_{\mathrm{rec}}=|G_r|$ and $G_{r,g(i)}=\{i\}$:
\begin{equation}
\mu_{i,b}=\frac{q_i^{\top}\bar k_b}{\sqrt d},\qquad
\widetilde Z_i^R=\sum_{b\in R_r}n_be^{\mu_{i,b}},\qquad
\widetilde N_i^R=\sum_{b\in R_r}n_be^{\mu_{i,b}}\bar v_b .
\label{eq:app-per-query-recovery}
\end{equation}
All per-query states are evaluated within one query-block launch. The summary range follows the exact token ranges and updates the same online-softmax accumulator; $G_{\mathrm{rec}}=|G_r|$ therefore changes the recovery weights without changing the execution granularity of the query block. Table~\ref{tab:recovery-operator-design} summarizes the three realizations.

\begin{table}[H]
\centering
\caption{\textbf{Recovery operator realizations.} The exact branch and block summaries are common; only the number of queries sharing a recovery state changes.}
\label{tab:recovery-operator-design}
\scriptsize
\setlength{\tabcolsep}{4pt}
\begin{tabular}{@{}lcllp{5.0cm}@{}}
\toprule
Grouping & $G_{\mathrm{rec}}$ & Query statistic & Exact set & Recovery state \\
\midrule
One query group & $1$ & Q128 mean $\bar q_r$ & shared $M_r$ & one state per query block; merge and cast \\
Two query groups & $2$ & Q64 means $\bar q_{r,g}$ & shared $M_r$ & up to two states per query block; group-mapped merge \\
One group per query & $|G_r|$ & token query $q_i$ & shared $M_r$ & one summary range per query block; same accumulator \\
\bottomrule
\end{tabular}
\end{table}

\paragraph{Approximation relation.}
For token logit $s_{i,j}=q_i^\top k_j/\sqrt d$, define the group center
$\nu_{r,b}=\bar q_r^\top\bar k_b/\sqrt d$. Since
$\mu_{i,b}=n_b^{-1}\sum_{j\in B_b}s_{i,j}$,
\begin{equation}
\frac{1}{n_b}\sum_{j\in B_b}(s_{i,j}-\nu_{r,b})^2
=
\frac{1}{n_b}\sum_{j\in B_b}(s_{i,j}-\mu_{i,b})^2
+(\mu_{i,b}-\nu_{r,b})^2,
\label{eq:app-per-query-mse-decomposition}
\end{equation}
where $\mu_{i,b}-\nu_{r,b}=(q_i-\bar q_r)^\top\bar k_b/\sqrt d$. For nested partitions, finer grouping reduces the query-sharing term, and per-query recovery removes it. Final attention error also depends on value dispersion, cross-block normalization, and error cancellation.

\paragraph{Normalization bound.}
For a valid block, the exact block denominator is
\begin{equation}
Z_{i,b}=\sum_{j\in B_b}e^{s_{i,j}},
\qquad
\widetilde Z_{i,b}=n_b e^{\mu_{i,b}}.
\label{eq:app-per-query-denominator}
\end{equation}
Because $\mu_{i,b}=n_b^{-1}\sum_{j\in B_b}s_{i,j}$, Jensen's inequality gives
$\widetilde Z_{i,b}\leq Z_{i,b}$. If $\Delta_{i,b}=\max_{j\in B_b}|s_{i,j}-\mu_{i,b}|$, then
\begin{equation}
\widetilde Z_{i,b}\leq Z_{i,b}\leq e^{\Delta_{i,b}}\widetilde Z_{i,b}.
\label{eq:app-per-query-denominator-range}
\end{equation}
Thus per-query recovery evaluates the approximation at the query-specific mean logit; $G_{\mathrm{rec}}=1$ shifts this mean by $\mu_{i,b}-\nu_{r,b}$.

\paragraph{Complexity and storage.}
For $T_q$ queries, $B$ legal blocks, selected-block count $K$, and head dimension $d$, the recovery-score work is $O((B-K)d)$, $O(2(B-K)d)$, and $O(T_q(B-K)d)$ for $G_{\mathrm{rec}}=1,2,|G_r|$, respectively. All queries share $O(Bd)$ summary storage per head. Relative to token-level exact attention over the omitted region, the key axis shrinks from approximately $(B-K)T_k$ tokens to $B-K$ entries.

\paragraph{Backend requirements.}
Equations~\eqref{eq:app-recovery-group-state}--\eqref{eq:app-recovery-stable-merge} are backend-independent for $G_{\mathrm{rec}}\in\{1,2\}$. The per-query path additionally requires a backend that admits summary ranges and masks into its online-softmax update. For Candidate-Constrained execution, $D_r=S_r$ and only $S_r\setminus M_r$ is recovered; approximation outside $S_r$ is governed by candidate-set coverage.

\subsection{Sol-Attn and modular recovery evidence}
Table~\ref{tab:sol-quality-latency} reports the Sol-Attn quality--latency pairs.
\begin{table}[H]
\centering
\caption{\textbf{Sol-Attn quality and latency.} Each entry pairs scores and E2E from the same generation batches.}
\label{tab:sol-quality-latency}
\scriptsize
\begin{tabular}{@{}crrrr@{}}
\toprule
$\tau$ & Prompts & AVG5 & Dynamic & E2E (s) \\
\midrule
0.5 & 96 & 0.836786 & 0.343750 & 230.931 \\
1 & 96 & 0.836001 & 0.333333 & 217.142 \\
2 & 96 & 0.834316 & 0.354167 & 200.498 \\
2.5 & 96 & 0.826244 & 0.333333 & 195.399 \\
\bottomrule
\end{tabular}
\end{table}

\paragraph{Recovery granularity on recorded tensors.}
Table~\ref{tab:granularity-recorded-tensors} fixes recorded Q/K/V and the exact-computation set while varying the number of queries represented by each recovery state. Wan uses 40 heads and 32,760 queries; H3 uses 56 heads and 37,715 queries with the 419-token prefix exact.

\begin{table}[H]
\centering
\caption{\textbf{Recovery granularity and attention-output error.} Relative Frobenius error to the matched Magi dense output. H3 sparsity is measured over 180 video blocks.}
\label{tab:granularity-recorded-tensors}
\scriptsize
\begin{tabular}{@{}lrrrrrr@{}}
\toprule
Recorded tensors & Sparsity (\%) & Exact-only & $G_{\mathrm{rec}}=1$ & $G_{\mathrm{rec}}=2$ & $G_{\mathrm{rec}}=4$ & $G_{\mathrm{rec}}=|G_r|$ \\
\midrule
Wan & 84.77 & 0.244772 & 0.225546 & 0.225052 & 0.224570 & 0.221035 \\
Wan & 79.69 & 0.203610 & 0.188967 & 0.188588 & 0.188212 & 0.185300 \\
Wan & 75.00 & 0.175278 & 0.163561 & 0.163246 & 0.162934 & 0.160435 \\
H3 step 0/layer 0 & 85.00 & 0.195251 & 0.188494 & 0.188220 & 0.187014 & 0.185484 \\
H3 step 0/layer 0 & 80.00 & 0.151185 & 0.150969 & 0.150668 & 0.149332 & 0.147318 \\
H3 step 0/layer 0 & 75.00 & 0.122497 & 0.125683 & 0.125621 & 0.125138 & 0.122773 \\
H3 step 1/layer 25 & 85.00 & 0.216530 & 0.227330 & 0.226449 & 0.224451 & 0.207742 \\
H3 step 1/layer 25 & 80.00 & 0.187319 & 0.200627 & 0.199708 & 0.197615 & 0.181331 \\
H3 step 1/layer 25 & 75.00 & 0.168374 & 0.183130 & 0.182203 & 0.180064 & 0.163914 \\
\bottomrule
\end{tabular}
\end{table}

At 80\% H3 sparsity, per-query recovery reduces Rel-L2 from 0.200627 with $G_{\mathrm{rec}}=1$ to 0.181331 on the same exact-computation set; exact-only is 0.187319.

\paragraph{Block-summary refinement.}
Table~\ref{tab:kv-summary-refinement} subdivides KV128 blocks into KV64 and KV32 summaries while preserving every exactly computed token. We sample four heads and eight query blocks per tensor set. Per-query error decreases at each refinement in both tensor sets.

\begin{table}[H]
\centering
\caption{\textbf{Block-summary refinement on recorded Wan attention.} Rel-L2 to exact dense attention on 256 sampled head/query pairs. Exact token sets are fixed across rows.}
\label{tab:kv-summary-refinement}
\scriptsize
\begin{tabular}{@{}llrrr@{}}
\toprule
Tensor & Recovery & KV128 & KV64 & KV32 \\
\midrule
480p, step 34/layer 14 & $G_{\mathrm{rec}}=1$ & 0.162607 & 0.162453 & 0.162238 \\
480p, step 34/layer 14 & Per-query & 0.157367 & 0.155045 & 0.152907 \\
720p, step 1/layer 14 & $G_{\mathrm{rec}}=1$ & 0.222351 & 0.223748 & 0.224492 \\
720p, step 1/layer 14 & Per-query & 0.208438 & 0.205411 & 0.203051 \\
\bottomrule
\end{tabular}
\end{table}

\paragraph{Modular composition and cost.}
Magi and FlexAttention combine the same recovery states with their exact outputs. Across 40 heads, three sparsity levels, and five output variants, the maximum aggregate backend difference is 0.039815\% relative Frobenius error, so the recovery state can be reused across exact executors. Table~\ref{tab:granularity-operator} reports recovery latency at fixed selected blocks.

\begin{table}[H]
\centering
\caption{\textbf{Recovery latency at fixed selected blocks on H200.} CUDA-event medians after warm-up.}
\label{tab:granularity-operator}
\scriptsize
\begin{tabular}{@{}rrrrr@{}}
\toprule
Sparsity (\%) & Exact-only (ms) & $G_{\mathrm{rec}}=1$ (ms) & $G_{\mathrm{rec}}=2$ (ms) & $G_{\mathrm{rec}}=4$ (ms) \\
\midrule
84.77 & 7.928480 & 8.050768 & 8.108096 & 8.154176 \\
79.69 & 9.550848 & 9.643008 & 9.669248 & 9.758224 \\
75.00 & 11.065664 & 11.201328 & 11.316608 & 11.486368 \\
\bottomrule
\end{tabular}
\end{table}

Table~\ref{tab:granularity-operator} shows that, relative to $G_{\mathrm{rec}}=1$, $G_{\mathrm{rec}}=2$ adds 0.026--0.115 ms and $G_{\mathrm{rec}}=4$ adds 0.103--0.285 ms. Table~\ref{tab:per-query-operator} gives the per-query comparison at 79.69\% sparsity.

\begin{table}[H]
\centering
\caption{\textbf{Per-query Magi/H200 timing at 79.69\% sparsity.} CUDA-event medians on the same exact-computation set.}
\label{tab:per-query-operator}
\scriptsize
\begin{tabular}{@{}lrr@{}}
\toprule
Implementation & Attention call (ms) & $\Delta$ vs.\ $G_{\mathrm{rec}}=1$ (ms) \\
\midrule
$G_{\mathrm{rec}}=1$ Magi & 9.849056 & - \\
Per-query summary & 10.475376 & $+0.626$ \\
\bottomrule
\end{tabular}
\end{table}

\paragraph{Per-query recovery on B200/FA4.}
Table~\ref{tab:b200-perquery-recording} evaluates the attention call with Q256/KV128 geometry on BF16 Wan inputs. Per-query recovery improves Rel-L2 at all three exact-block counts with $0.585$--$0.668$ ms additional latency.

\begin{table}[H]
\centering
\caption{\textbf{B200/FA4 recovery on recorded Wan Q/K/V.} Rel-L2 uses the same-input FA4 dense reference.}
\label{tab:b200-perquery-recording}
\scriptsize
\begin{tabular}{@{}rrrrr@{}}
\toprule
$K$ & Exact-only (ms) & Per-query (ms) & Exact-only Rel-L2 & Per-query Rel-L2 \\
\midrule
39 & 3.609632 & 4.194176 & 0.274792 & 0.268425 \\
52 & 4.453952 & 5.087616 & 0.232193 & 0.227893 \\
64 & 5.192336 & 5.860064 & 0.196294 & 0.193472 \\
\bottomrule
\end{tabular}
\end{table}

\subsection{MiniMax-H3 replication}
\label{app:independent-evaluation-results}

Table~\ref{tab:h3-seed42-96} reports an independent MiniMax-H3 replication on the same prompt set.

\begin{table}[H]
\centering
\caption{\textbf{MiniMax-H3 seed-42 replication on 96 prompts.} All rows use BSA and Q128/KV128.}
\label{tab:h3-seed42-96}
\scriptsize
\begin{tabular}{@{}lrrrr@{}}
\toprule
Method & Sparsity & AVG5 & E2E (s) & Speedup \\
\midrule
Dense & 0.00\% & 0.835780 & 133.794 & 1.000$\times$ \\
QUASAR Full-Domain & 79.79\% & 0.829590 & 99.291 & 1.348$\times$ \\
QUASAR XAttention Candidate & 79.79\% & 0.830013 & 106.065 & 1.261$\times$ \\
\bottomrule
\end{tabular}
\end{table}

\section{Numerical validation on recorded attention tensors}
\label{app:numerical-validation}

We record Q/K/V at diffusion step 34 and transformer layer 14, use all 40 attention heads, and select one evenly spaced query row from each of the 256 query blocks, giving 10,240 rows per configuration. Draft uses its query-dependent candidate sets; XAttention uses 156 of 256 blocks. Score products use FP32 and reductions use FP64 with log-sum-exp stabilization. Table~\ref{tab:appendix-recovery-validation} reports recovery error and improvement on these recorded rows.

\begin{table}[H]
\centering
\caption{\textbf{Recovery error on recorded attention.} Max residual is the largest decomposition residual; Improved is the fraction of rows satisfying Eq.~\eqref{eq:recovery-improvement-exact} relative to dense attention.}
\label{tab:appendix-recovery-validation}
\scriptsize
\setlength{\tabcolsep}{4pt}
\begin{tabular}{@{}lcrrrr@{}}
\toprule
\textbf{Domain} & \textbf{Sparsity} & \textbf{Rows} & \textbf{Max residual} & \textbf{Improved (\%)} & \textbf{Median gain (\%)} \\
\midrule
Full-Domain & 84.77\% & 10,240 & $1.51\times10^{-15}$ & 95.44 & 4.94 \\
Full-Domain & 79.69\% & 10,240 & $1.40\times10^{-15}$ & 95.92 & 4.50 \\
Full-Domain & 75.00\% & 10,240 & $1.32\times10^{-15}$ & 96.29 & 4.42 \\
Draft Candidate & 84.77\% & 10,240 & $1.81\times10^{-15}$ & 93.31 & 3.46 \\
Draft Candidate & 79.69\% & 10,240 & $1.32\times10^{-15}$ & 93.28 & 3.06 \\
Draft Candidate & 75.00\% & 10,240 & $1.52\times10^{-15}$ & 93.12 & 2.88 \\
XAttention Candidate & 84.77\% & 10,240 & $1.63\times10^{-15}$ & 93.46 & 3.74 \\
XAttention Candidate & 79.69\% & 10,240 & $1.40\times10^{-15}$ & 93.50 & 3.39 \\
XAttention Candidate & 75.00\% & 10,240 & $1.34\times10^{-15}$ & 93.51 & 3.30 \\
\bottomrule
\end{tabular}
\end{table}

Table~\ref{tab:appendix-recovery-validation} shows that the decomposition residual is at machine precision, the pairwise bound has median bound-to-error ratios of 1.04--1.07, and recovery improves accuracy on 93.1--96.3\% of rows.

\begin{table}[H]
\centering
\caption{\textbf{Error relative to dense attention on recorded rows.} Rel.\ errors and bounds are aggregate Frobenius ratios. ``Condition'' is the fraction satisfying the pairwise sufficient condition.}
\label{tab:dense-output-bound}
\scriptsize
\setlength{\tabcolsep}{3.5pt}
\begin{tabular}{@{}lcrrrrr@{}}
\toprule
\textbf{Selection} & \textbf{Sparsity} & \textbf{Exact-only} & \textbf{Recovered} & \textbf{Bound} & \textbf{Condition} & \textbf{Improved} \\
\midrule
Full-Domain & 84.77\% & 28.91\% & 26.92\% & 29.24\% & 34.61\% & 95.44\% \\
Full-Domain & 79.69\% & 23.86\% & 22.37\% & 24.13\% & 36.81\% & 95.92\% \\
Full-Domain & 75.00\% & 20.64\% & 19.46\% & 20.85\% & 39.50\% & 96.29\% \\
Draft Candidate & 84.77\% & 28.91\% & 27.31\% & 32.20\% & 9.70\% & 96.02\% \\
Draft Candidate & 79.69\% & 23.85\% & 22.73\% & 26.79\% & 9.21\% & 96.42\% \\
Draft Candidate & 75.00\% & 20.63\% & 19.81\% & 23.28\% & 9.49\% & 96.77\% \\
XAttention Candidate & 84.77\% & 28.92\% & 27.27\% & 32.61\% & 11.21\% & 95.86\% \\
XAttention Candidate & 79.69\% & 23.86\% & 22.70\% & 27.22\% & 11.32\% & 96.30\% \\
XAttention Candidate & 75.00\% & 20.64\% & 19.77\% & 23.76\% & 11.72\% & 96.51\% \\
\bottomrule
\end{tabular}
\end{table}

At 79.69\% sparsity, Full-Domain error falls from 23.86\% to 22.37\% with a 24.13\% bound. Draft and XAttention fall from 23.85\%/23.86\% to 22.73\%/22.70\%, with bounds 26.79\%/27.22\% after including the outside-candidate term. The bound holds on all 92,160 evaluated query--head/configuration pairs. Table~\ref{tab:appendix-candidate-migration-validation} reports the corresponding selected-set changes on the same recorded rows.

\begin{table}[H]
\centering
\caption{\textbf{Selected-set changes on recorded rows.} Nonzero is the fraction of rows whose Full-Domain and Candidate-Constrained exact-computation sets differ; $\overline\eta$ and $\overline{\|\Delta O\|_2}$ are mean displaced mass and mean output change.}
\label{tab:appendix-candidate-migration-validation}
\scriptsize
\setlength{\tabcolsep}{4pt}
\begin{tabular}{@{}lcrrrrr@{}}
\toprule
\textbf{Selection} & \textbf{Sparsity} & \textbf{Selection recall} & \textbf{Nonzero} & $\boldsymbol{\overline\eta}$ & $\boldsymbol{\overline{\|\Delta O\|_2}}$ & \textbf{Max residual} \\
\midrule
Draft Candidate & 84.77\% & 0.999637 & 1.04\% & 0.000266 & 0.001652 & $3.43\times10^{-15}$ \\
Draft Candidate & 79.69\% & 0.998201 & 5.58\% & 0.001315 & 0.007779 & $3.54\times10^{-15}$ \\
Draft Candidate & 75.00\% & 0.993633 & 17.71\% & 0.003977 & 0.020648 & $4.42\times10^{-15}$ \\
XAttention Candidate & 84.77\% & 0.999897 & 0.27\% & 0.000166 & 0.001324 & $3.24\times10^{-15}$ \\
XAttention Candidate & 79.69\% & 0.999801 & 0.69\% & 0.000261 & 0.001977 & $2.78\times10^{-15}$ \\
XAttention Candidate & 75.00\% & 0.999649 & 1.32\% & 0.000393 & 0.002486 & $2.95\times10^{-15}$ \\
\bottomrule
\end{tabular}
\end{table}

\section{Hierarchical recovery bounds and refinements}
\label{app:recovery-bound}

\subsection{Group-wise recovery definitions}
\label{app:recovery-analysis-definitions}
For the following analysis, all exact quantities are defined over the same KV tiles $D_r=M_r\mathbin{\dot\cup}R_r$. Let
$D_r^+=\{b\in D_r:n_b>0\}$ and $R_r^+=\{b\in R_r:n_b>0\}$. Blocks with no valid token have zero contribution and are omitted. For every $b\in D_r^+$, define
\begin{equation}
Z_{i,b}=\sum_{j\in B_b\cap\mathcal V_r}e^{s_{ij}},
\qquad
N_{i,b}=\sum_{j\in B_b\cap\mathcal V_r}e^{s_{ij}}v_j,
\qquad
 o_{i,b}=\frac{N_{i,b}}{Z_{i,b}},
\label{eq:recovery-exact-block-state}
\end{equation}
where $s_{ij}=q_i^\top k_j/\sqrt d$. Define the exact selected and recovered states by
\begin{equation}
\begin{aligned}
Z_i^M&=\sum_{b\in M_r\cap D_r^+}Z_{i,b},
\quad N_i^M=\sum_{b\in M_r\cap D_r^+}N_{i,b},
\quad O_i^M=\frac{N_i^M}{Z_i^M},\\
Z_i^R&=\sum_{b\in R_r^+}Z_{i,b},
\quad O_i^R=\frac{1}{Z_i^R}\sum_{b\in R_r^+}N_{i,b}.
\end{aligned}
\label{eq:recovery-selected-recovered-states}
\end{equation}
The exact output on the selection domain is $O_i=(N_i^M+Z_i^RO_i^R)/(Z_i^M+Z_i^R)$. Let $\widehat O^R_{r,g}=\widehat N^R_{r,g}/\widehat Z^R_{r,g}$; the branch weights $\alpha_i$ and $\widehat\alpha_{i,g}$ are those in Eqs.~\eqref{eq:main-exact-branch-mixture} and~\eqref{eq:main-recovered-branch-weight}. For a fixed query $i\in G_{r,g(i)}$, abbreviate
$\widehat O^R_i=\widehat O^R_{r,g(i)}$, $\widehat\alpha_i=\widehat\alpha_{i,g(i)}$,
$\widehat Z_i^R=\widehat Z^R_{r,g(i)}$, and $\widehat N_i^R=\widehat N^R_{r,g(i)}$.
The exact-only reference is the identity
\begin{equation}
O_i-O_i^M=\alpha_i(O_i^R-O_i^M),
\qquad
E_i^{\mathrm{exact}}:=\|O_i-O_i^M\|_2=\alpha_i\Delta_i^{RM},
\quad
\Delta_i^{RM}:=\|O_i^R-O_i^M\|_2.
\label{eq:exact-only-baseline}
\end{equation}
We use the standard convention
\begin{equation}
\operatorname{TV}(P,Q)=\frac12\sum_x|P(x)-Q(x)|=\sup_A|P(A)-Q(A)|.
\label{eq:standard-tv-convention}
\end{equation}

For $b\in R_r^+$, let
\begin{equation}
\beta_{i,b}=\frac{Z_{i,b}}{Z_i^R},
\qquad
\widehat\beta_{r,g,b}=\frac{\widehat Z^R_{r,g,b}}{\widehat Z^R_{r,g}},
\qquad
\widehat Z^R_{r,g,b}=n_b e^{\rho_{r,g,b}^{\Gamma}},
\qquad
\pi_{i,b,j}=\frac{e^{s_{ij}}}{Z_{i,b}},
\qquad
\nu_{b,j}=\frac1{n_b},
\label{eq:recovery-hierarchical-distributions}
\end{equation}
and define
\begin{equation}
\tau_{i,b}^{\mathrm{tok}}=\operatorname{TV}(\pi_{i,b},\nu_b),
\qquad
\tau_{i,g}^{\mathrm{blk}}=\operatorname{TV}(\beta_i,\widehat\beta_{r,g}),
\label{eq:recovery-hierarchical-tv}
\end{equation}
with $\bar v_b=\sum_j\nu_{b,j}v_j$,
$D_b^V=\max_{j,k\in B_b\cap\mathcal V_r}\|v_j-v_k\|_2$, and
$D_R^{\bar V}=\max_{b,c\in R_r^+}\|\bar v_b-\bar v_c\|_2$.

\subsection{Hierarchical bound: proof and pairwise refinement}
\label{app:hierarchical-vblock-proof}
Fix an arbitrary query $i\in G_{r,g(i)}$ and use the state of its fixed
query group. Assume $Z_i^M,Z_i^R,\widehat Z^R_{r,g(i)}>0$. Since
\[
O_i=(1-\alpha_i)O_i^M+\alpha_i O_i^R,
\qquad
\widehat O_i=(1-\widehat\alpha_i)O_i^M+\widehat\alpha_i\widehat O^R_{r,g(i)},
\]
subtracting gives
\begin{equation}
\widehat O_i-O_i
=\widehat\alpha_i(\widehat O^R_{r,g(i)}-O_i^R)
+(\widehat\alpha_i-\alpha_i)(O_i^R-O_i^M).
\label{eq:appendix-branch-mixture-identity}
\end{equation}
For $b\in R_r^+$, let $\bar v_b=\sum_j\nu_{b,j}v_j$. Then
\begin{equation}
\widehat O^R_{r,g(i)}-O_i^R
=\sum_{b\in R_r^+}\beta_{i,b}(\bar v_b-o_{i,b})
+\sum_{b\in R_r^+}(\widehat\beta_{r,g(i),b}-\beta_{i,b})\bar v_b.
\label{eq:appendix-conditional-two-level}
\end{equation}
Combining Eqs.~\eqref{eq:appendix-branch-mixture-identity} and
\eqref{eq:appendix-conditional-two-level} proves the exact three-level identity in
Theorem~\ref{thm:hierarchical-vblock}.

For the first sum, the expectation bound using total variation and diameter~\cite{gibbs2002probabilitymetrics}, with the convention in Eq.~\eqref{eq:standard-tv-convention}, gives
\begin{equation}
\|\bar v_b-o_{i,b}\|_2
\leq \tau_{i,b}^{\mathrm{tok}}D_b^V.
\end{equation}
For the second sum, the same inequality applied to $b\mapsto\bar v_b$ gives
\begin{equation}
\left\|\sum_b(\widehat\beta_{r,g(i),b}-\beta_{i,b})\bar v_b\right\|_2
\leq \tau_{i,g(i)}^{\mathrm{blk}}D_R^{\bar V}.
\end{equation}
The triangle inequality proves Eq.~\eqref{eq:hierarchical-vblock-bound}.

If $R_r^+=\varnothing$, the recovery state is empty and the merged output equals the exact selected-branch output; if $|R_r^+|=1$, the between-block term vanishes. Constant values or uniform within-block logits make the corresponding local term zero.

\paragraph{Expanded directional terms.}
The vectors used in Eq.~\eqref{eq:pairwise-recovery-bound} are
\begin{equation}
\begin{aligned}
 x_i&=\widehat\alpha_i\sum_{b\in R_r^+}\beta_{i,b}(\bar v_b-o_{i,b}),\\
 y_i&=\widehat\alpha_i\sum_{b\in R_r^+}(\widehat\beta_{r,g(i),b}-\beta_{i,b})\bar v_b,\\
 z_i&=(\widehat\alpha_i-\alpha_i)(O_i^R-O_i^M),
\end{aligned}
\label{eq:recovery-decomposition-vectors}
\end{equation}

\paragraph{Pairwise refinement.}
\label{app:recovery-pairwise-definition}
The bound applies to either KV domain, $D_r=\Omega_\Gamma$ or $D_r=S_r^{\mathrm{CC}}$, independently of candidate containment. To retain cancellation between terms in the hierarchical decomposition, let $x_i,y_i,z_i$ denote the three vector terms in Eq.~\eqref{eq:hierarchical-vblock-exact-decomposition}, and $b_x,b_y,b_z$ their respective bounds in Eq.~\eqref{eq:hierarchical-vblock-bound}. Applying the triangle inequality after pairing two vector terms gives
\begin{equation}
B_i^{\mathrm{pair}}=\min\left\{\|x_i+y_i\|_2+b_z,\;\|x_i+z_i\|_2+b_y,\;\|y_i+z_i\|_2+b_x\right\}.
\label{eq:pairwise-recovery-bound}
\end{equation}
The three pairings give $\|\widehat O_i-O_i\|_2\leq B_i^{\mathrm{pair}}\leq b_x+b_y+b_z$. The preceding proof gives the expanded terms.

\subsection{Recovery versus exact-only attention}
\label{app:recovery-improvement-proof}
Define
\begin{equation}
\mathcal C_i^R=\sum_{b\in R_r^+}\beta_{i,b}\tau_{i,b}^{\mathrm{tok}}D_b^V+\tau_{i,g(i)}^{\mathrm{blk}}D_R^{\bar V}.
\label{eq:recovery-distortion-coefficient}
\end{equation}

\paragraph{Improvement from recovery.}
The primary hierarchical bound and $E_i^{\mathrm{exact}}=\alpha_i\Delta_i^{RM}$ imply
\begin{equation}
\widehat\alpha_i\mathcal C_i^R+|\widehat\alpha_i-\alpha_i|\Delta_i^{RM}<\alpha_i\Delta_i^{RM}
\quad\Longrightarrow\quad
E_i^{\mathrm{rec}}<E_i^{\mathrm{exact}}.
\label{eq:recovery-improvement-sufficient}
\end{equation}
The refined decomposition bound gives the sharper a-posteriori sufficient condition
\begin{equation}
B_i^{\mathrm{pair}}<E_i^{\mathrm{exact}}
\quad\Longrightarrow\quad
E_i^{\mathrm{rec}}<E_i^{\mathrm{exact}}.
\label{eq:pairwise-improvement-sufficient}
\end{equation}
If $\widehat Z^R_{r,g(i)}=Z_i^R$ and $\alpha_i>0$, the comparison is exact:
\begin{equation}
E_i^{\mathrm{rec}}<E_i^{\mathrm{exact}}
\quad\Longleftrightarrow\quad
\|\widehat O^R_{r,g(i)}-O_i^R\|_2<\Delta_i^{RM}.
\label{eq:recovery-improvement-iff}
\end{equation}
Without any normalization assumption, the exact a posteriori criterion is
\begin{equation}
E_i^{\mathrm{rec}}<E_i^{\mathrm{exact}}
\quad\Longleftrightarrow\quad
\|\widehat O_i-O_i\|_2<\|O_i^M-O_i\|_2,
\label{eq:recovery-improvement-exact}
\end{equation}
which is the criterion reported as ``Improved'' in Table~\ref{tab:appendix-recovery-validation}. The bound-based conditions above are sufficient conditions that can be checked before computing $O_i$.

\subsection{Input-dependent refinement}
\label{app:qk-recovery-geometry}
For $i\in G_r$ and $j\in B_b\cap\mathcal V_r$, define
\begin{equation}
\begin{aligned}
\bar k_{r,b}^{\mathcal V}
&=
\frac{1}{n_b}\sum_{j\in B_b\cap\mathcal V_r}k_j,
\qquad
\mu_{i,b}^{Q,G}
&=\frac{(q_i-\bar q_{r,g(i)})^\top\bar k_b}{\sqrt d},\\
\nu_{i,b}^{\mathrm{val}}
&=\frac{q_i^\top(\bar k_{r,b}^{\mathcal V}-\bar k_b)}{\sqrt d},
\qquad
\xi_{i,bj}
&=\frac{q_i^\top(k_j-\bar k_{r,b}^{\mathcal V})}{\sqrt d}.
\end{aligned}
\end{equation}
The centroid over valid tokens is defined only for $n_b>0$. Consequently,
$\mathbb E_{u_b}\xi_{i,bj}=0$, where $u_b$ is uniform on
$B_b\cap\mathcal V_r$, and the token logit admits the exact decomposition
\begin{equation}
s_{ij}=\rho_{r,g(i),b}^{\Gamma}+\mu_{i,b}^{Q,G}+\nu_{i,b}^{\mathrm{val}}+\xi_{i,bj},
\qquad
m_{i,b}:=\log\frac{Z_{i,b}}{\widehat Z^R_{r,g(i),b}}
=\mu_{i,b}^{Q,G}+\nu_{i,b}^{\mathrm{val}}+\psi_{i,b},
\label{eq:qk-recovery-expansion}
\end{equation}
where $\psi_{i,b}=\log\mathbb E_{u_b}e^{\xi_{i,bj}}$. Since
$\mathbb E_{u_b}\xi_{i,bj}=0$, Jensen and Hoeffding's lemma~\cite{hoeffding1963probability} yield
\begin{equation}
0\leq\psi_{i,b}\leq\frac{\omega_{i,b}^2}{8},
\qquad
\omega_{i,b}=\max_{j\in B_b\cap\mathcal V_r}\xi_{i,bj}-\min_{j\in B_b\cap\mathcal V_r}\xi_{i,bj}.
\label{eq:qk-recovery-hoeffding}
\end{equation}
Thus sharing a query representation within the group contributes $\mu_{i,b}^{Q,G}$, valid-token mismatch contributes
$\nu_{i,b}^{\mathrm{val}}$, and key variation among valid tokens in the block contributes
the term $\psi_{i,b}$, whose upper bound depends on the within-block logit range.

\paragraph{Direct logit-range bound.}
\label{app:direct-logit-bound}
For the exact and recovered token distributions, the log-probability ratio has range $h_i$, which gives a bound expressed through logit ranges without exponential growth in the maximum logit deviation. Let $\widetilde s_{ij}=s_{ij}$ on selected blocks and $\widetilde s_{ij}=\rho_{r,g(i),b}^{\Gamma}$ on recovered blocks. For $D=D_r$, let $\mathcal X_{i,D}=\bigcup_{b\in D}(B_b\cap\mathcal V_r)$ be the valid-token set. Define
\begin{equation}
\delta_{ij}=s_{ij}-\widetilde s_{ij},\qquad
h_i=\max_j\delta_{ij}-\min_j\delta_{ij},\qquad
D_{V,D}=\max_{j,k\in\mathcal X_{i,D}}\|v_j-v_k\|_2.
\end{equation}
\begin{corollary}[Absolute error bound from logit ranges]
\label{cor:logit-range-absolute-error}
For finite logits on the common nonempty valid domain,
\begin{equation}
\|\widehat O_i-O_i^D\|_2
\leq B_i^{\mathrm{logit}}(D)
:=D_{V,D}\tanh(h_i/4)
\leq D_{V,D}\tanh(\varepsilon_i/2)
\label{eq:direct-logit-range-bound}
\end{equation}
whenever $\varepsilon_i\geq0$ and $|s_{ij}-\rho_{r,g(i),b}^{\Gamma}|\leq\varepsilon_i$ on all recovered tokens. The last bound also holds with any valid upper bound $\overline D_{V,D}$ on $D_{V,D}$. If $0<\tau<\overline D_{V,D}$, the explicit condition
\begin{equation}
\varepsilon_i\leq 2\operatorname{arctanh}(\tau/\overline D_{V,D})
\quad\Longrightarrow\quad
\|\widehat O_i-O_i^D\|_2\leq\tau
\label{eq:explicit-absolute-error-condition}
\end{equation}
is sufficient for the requested absolute tolerance.
\end{corollary}
\begin{proof}
The exact and recovered token distributions share the selected-token scores and differ by $\delta_{ij}$ on recovered tokens; their log-probability ratio is $\delta_{ij}$ plus a constant, so its range is $h_i$. Apply the bound relating total variation to Hilbert's projective metric~\cite{cohen2023hyperbolic}, followed by the expectation bound using total variation and diameter. Selected tokens have $\delta_{ij}=0$, and recovered tokens satisfy $|\delta_{ij}|\leq\varepsilon_i$, giving $h_i\leq2\varepsilon_i$. Monotonicity of $\tanh$ proves the tolerance implication.
\end{proof}
One choice that avoids enumerating all query--key logits is
\begin{equation}
\begin{aligned}
r_b^K&=\max_{j\in B_b\cap\mathcal V_r}\|k_j-\bar k_b\|_2,\\
\varepsilon_i&=\max_{b\in R_r^+}
\frac{\|q_i-\bar q_{r,g(i)}\|_2\|\bar k_b\|_2+\|q_i\|_2 r_b^K}{\sqrt d}.
\end{aligned}
\label{eq:input-geometry-logit-bound}
\end{equation}
This follows by writing $q_i^\top k_j-\bar q_{r,g(i)}^\top\bar k_b=(q_i-\bar q_{r,g(i)})^\top\bar k_b+q_i^\top(k_j-\bar k_b)$ and applying Cauchy--Schwarz. The first term measures query sharing and vanishes for per-query recovery; the second measures within-block key variation. Both are computed from input summaries.

\subsection{Recovery with a restricted candidate set}
\label{app:candidate-domain-recovery}
For Candidate-Constrained recovery, write $S=S_r^{\mathrm{CC}}$, let
$U_r^{\mathrm{out}}=\Omega_\Gamma\setminus S$, and let $O_i^S,O_i^{U}$ be exact
outputs on the two domains. If $\lambda_i^S=Z_i^S/Z_i^\Omega$, then
\begin{equation}
\|\widehat O_i^{\mathrm{CC}}-O_i^\Omega\|_2
\leq\|\widehat O_i^{\mathrm{CC}}-O_i^S\|_2
+(1-\lambda_i^S)\|O_i^S-O_i^{U}\|_2.
\label{eq:candidate-domain-recovery-decomposition}
\end{equation}
For Candidate-Constrained recovery, the hierarchical bound applies within the KV tiles, and Eq.~\eqref{eq:candidate-domain-recovery-decomposition} accounts for the contribution outside the candidate set.

\begin{corollary}[Bounds relative to dense attention]
\label{cor:dense-output-relative-recovery}
Assume a nonempty set of valid tokens and the corresponding hypotheses of the recovery bounds. For either selection domain, let
\begin{equation}
B_i^{\mathrm{tot}}=
\begin{cases}
B_i^{\mathrm{hier}}(\Omega_\Gamma), & \text{Full-Domain},\\
B_i^{\mathrm{hier}}(S)+(1-\lambda_i^S)\|O_i^S-O_i^U\|_2, & \text{Candidate},
\end{cases}
\end{equation}
with the outside term defined as zero if $U$ is empty. Then
$\|\widehat O_i-O_i^\Omega\|_2\leq B_i^{\mathrm{tot}}$.
For any collection $I$ of query/head rows with $\sum_{i\in I}\|O_i^\Omega\|_2^2>0$, stack the corresponding outputs into matrices. Their relative Frobenius error satisfies
\begin{equation}
\frac{\|\widehat O_I-O_I^\Omega\|_F}{\|O_I^\Omega\|_F}
\leq
\frac{\sqrt{\sum_{i\in I}(B_i^{\mathrm{tot}})^2}}
{\sqrt{\sum_{i\in I}\|O_i^\Omega\|_2^2}}.
\label{eq:relative-frobenius-recovery-bound}
\end{equation}
For the exact output $O_i^M$ on the same exact-computation set, the following condition guarantees that recovery reduces error relative to dense attention:
\begin{equation}
B_i^{\mathrm{tot}}<\|O_i^M-O_i^\Omega\|_2
\quad\Longrightarrow\quad
\|\widehat O_i-O_i^\Omega\|_2<\|O_i^M-O_i^\Omega\|_2.
\label{eq:dense-output-improvement}
\end{equation}
\end{corollary}
\begin{proof}
The aggregate comparison uses the primary hierarchical bound; the pairwise quantities shown here are auxiliary bounds. For Candidate recovery, use the exact identity
$O_i^\Omega=\lambda_i^S O_i^S+(1-\lambda_i^S)O_i^U$ and the triangle inequality. Full-Domain has no domain-restriction term. Squaring the nonnegative row-wise bounds, summing, taking square roots, and dividing by the positive reference norm proves Eq.~\eqref{eq:relative-frobenius-recovery-bound}. Comparing the absolute bound with the selected-set error proves Eq.~\eqref{eq:dense-output-improvement}.
\end{proof}

\end{document}